\pdfoutput=1
\documentclass[10pt,letterpaper]{article}

\newif\ifpreprint
\preprinttrue % Set \preprintfalse for double-blind conference review

\usepackage[margin=0.92in,headheight=14pt]{geometry}
\usepackage[T1]{fontenc}
\usepackage[utf8]{inputenc}
\usepackage{lmodern}
\usepackage{microtype}
\usepackage{amsmath,amssymb,amsfonts,amsthm,bm}
\usepackage{booktabs}
\usepackage{array}
\usepackage{tabularx}
\usepackage{multirow}
\usepackage{xcolor}
\usepackage{tikz}
\usetikzlibrary{arrows.meta,positioning,calc,shapes.geometric}
\usepackage{caption}
\usepackage{enumitem}
\usepackage{fancyhdr}
\usepackage[numbers,sort&compress]{natbib}
\usepackage{xurl}
\usepackage[colorlinks=true,linkcolor=cbBlue,citecolor=cbBlue,urlcolor=cbBlue]{hyperref}

\definecolor{cbBlue}{HTML}{005A94}
\definecolor{cbOrange}{HTML}{C65900}
\definecolor{cbGreen}{HTML}{007B5A}
\definecolor{cbGray}{HTML}{4A4A4A}
\definecolor{cbRed}{HTML}{B3261E}
\definecolor{cbLightBg}{HTML}{F4F7FA}
\definecolor{cbWarnBg}{HTML}{FFF8F1}

\setlist[enumerate]{nosep,leftmargin=1.8em,topsep=2.5pt,itemsep=2pt}
\setlist[itemize]{nosep,leftmargin=1.5em,topsep=2.5pt,itemsep=2pt}

\newcommand{\papertitle}{HeCo: Fast--Slow Hebbian Co-Processors for Frozen Language Models}
\newcommand{\papersubtitle}{Compositional State Tracking with Single-Token Answers and Optimizer-Free Updates}
\ifpreprint
  \hypersetup{pdftitle={\papertitle},pdfauthor={Qifei Wu},pdflang={en-US}}
\else
  \hypersetup{pdftitle={\papertitle},pdfauthor={Anonymous Authors},pdflang={en-US}}
\fi

\ifpreprint
\else
\fi
\newcolumntype{Y}{>{\raggedright\arraybackslash}X}
\newcolumntype{C}{>{\centering\arraybackslash}X}
\newtheorem{proposition}{Proposition}
\newtheorem{corollary}{Corollary}
\theoremstyle{remark}
\newtheorem{remark}{Remark}
\newcounter{algocf}

\makeatletter
\renewcommand\section{\@startsection{section}{1}{\z@}%
  {-10pt \@plus -2pt \@minus -2pt}%
  {4pt \@plus 1pt}%
  {\normalfont\large\bfseries\sffamily\color{cbBlue!88!black}}}
\renewcommand\subsection{\@startsection{subsection}{2}{\z@}%
  {-7.5pt \@plus -2pt \@minus -1pt}%
  {2.8pt \@plus 1pt}%
  {\normalfont\normalsize\bfseries\sffamily\color{black}}}
\renewcommand\subsubsection{\@startsection{subsubsection}{3}{\z@}%
  {-6pt \@plus -1pt \@minus -1pt}%
  {2pt \@plus 1pt}%
  {\normalfont\normalsize\bfseries}}
\makeatother

\begin{document}

% ============================================================
% Title & Author Block
% ============================================================
\begin{center}
  {\LARGE\bfseries\sffamily HeCo: Fast--Slow Hebbian Co-Processors for\\[2pt]
   Frozen Language Models\par}
  \vspace{3pt}
  {\large\bfseries\sffamily\color{cbGray!95!black} \papersubtitle\par}
  \vspace{6pt}
  \ifpreprint
    {\normalsize\bfseries Qifei Wu\par}
    \vspace{1.5pt}
    {\small\color{cbGray} Independent Researcher \qquad \texttt{\href{mailto:hawk.wu4@gmail.com}{hawk.wu4@gmail.com}}\par}
  \else
    {\normalsize\bfseries Anonymous Authors\par}
    \vspace{1.5pt}
    {\small\color{cbGray} Paper under double-blind review\par}
  \fi
\end{center}

\vspace{2pt}

% ============================================================
% Abstract
% ============================================================
\noindent\colorbox{cbLightBg}{%
  \parbox{\dimexpr\linewidth-2\fboxsep\relax}{%
    \vspace{4.5pt}
    \noindent{\small\textbf{\sffamily Abstract.}\quad
    Following a sequence of state-changing instructions requires remembering each entity's episode-specific starting state while reusing---or revising---the underlying transition rules across episodes. To isolate these two memory functions without modifying pretrained weights, we introduce \textbf{HeCo}, an external fast--slow Hebbian co-processor placed between the final normalization layer and vocabulary head of frozen dense ($4.63\text{B}$) and mixture-of-experts ($25.23\text{B}$) Gemma~4 models. Within each episode, fast outer-product memory binds entity names to initial states and resets afterward; across episodes, a $4\text{ KiB}$ slow bank updates four transition operators from paired feedback via local cross-covariance averaging. Trained solely on single-step examples, the interface composes supplied multi-step operator chains internally and emits a single answer token. On symbolic benchmarks, substituting another episode's fast bindings drops single-step accuracy from $100\%$ to $12.32\%$ on both backbones, whereas rebuilding cleared slow operators from paired feedback restores $100\%$ with the interface fixed. On $512$ post-freeze three-step episodes per backbone using new entity names and a held-out initial-state phrasing, six frozen checkpoints average $43.73\%$ exact match on Dense and $94.15\%$ on MoE, compared with $0.27\%$ and $0.00\%$ for $160$-token native prompts that nearly always hit the generation limit. After an unannounced rule switch, step-$1/8$ local averaging reaches the steady-state recovery threshold across all $16$ stream conditions per backbone without an optimizer (while an online gradient bank recovers throughout at higher cumulative accuracy), and support-free norm-scaled readout leaves all $320$ GSM8K greedy prefixes unchanged ($\Delta\mathrm{NLL}\le +8.56\times 10^{-6}$ on WikiText-103).}
    \vspace{4.5pt}
  }%
}

\vspace{2pt}

% ============================================================
% 1. Introduction
% ============================================================
\section{Introduction}
\label{sec:intro}

When a language model follows a sequence of state-changing instructions, an incorrect final answer can stem either from losing an entity's starting state or from misapplying a transition rule along the chain. Consider an entity initialized at state~$2$ on an eight-state cycle: applying shifts of $+2$, $+1$, and $+3$ advances the state through $4$ and $5$ to $0$. The next episode may bind the same entity name to a new starting state while keeping the transition rules intact; conversely, if the environment later alters the rules, retaining the right initial binding no longer suffices.

\begin{figure}[!b]
\centering
\resizebox{\linewidth}{!}{%
\begin{tikzpicture}[font=\footnotesize, >=Latex]
  % External memory circuit
  \node[draw=cbGray, thick, rounded corners=3pt, fill=cbGray!7, text width=3.55cm, minimum height=0.86cm, align=center] (llm) at (1.82, 2.52) {\textbf{Frozen Gemma~4}\\[-1pt]\scriptsize Dense $4.63\text{B}$ / MoE $25.23\text{B}$};
  \node[draw=cbGray, rounded corners=3pt, fill=white, text width=6.05cm, minimum height=0.86cm, align=center] (cond) at (7.58, 2.52) {\textbf{Episode Feature Conditioning}\\[-1pt]\scriptsize Centering (Dense) / Polar whitening (MoE)};

  \node[draw=cbBlue, thick, rounded corners=3pt, fill=cbBlue!8, text width=1.60cm, minimum height=1.02cm, align=center] (ra) at (0.80, 0.66) {\textbf{Region A}\\[-1pt]\scriptsize Encode key};
  \node[draw=cbBlue, thick, rounded corners=3pt, fill=cbBlue!8, text width=1.70cm, minimum height=1.02cm, align=center] (rb) at (4.18, 0.66) {\textbf{Region B}\\[-1pt]\scriptsize Relay state};
  \node[draw=cbBlue, thick, rounded corners=3pt, fill=cbBlue!8, text width=1.80cm, minimum height=1.02cm, align=center] (rc) at (8.82, 0.66) {\textbf{Region C}\\[-1pt]\scriptsize Route \& decode};
  \node[draw=cbGray, thick, rounded corners=3pt, fill=cbGray!7, text width=2.08cm, minimum height=1.02cm, align=center] (head) at (11.78, 0.66) {\textbf{Frozen head}\\[-1pt]\scriptsize One token};

  \draw[->, cbGray, semithick] (llm.east) -- (cond.west);
  \coordinate (bus) at (7.58, 1.70);
  \draw[cbGray, semithick] (cond.south) -- (bus);
  \draw[->, cbGray, semithick] (bus) -| (ra.north);
  \draw[->, cbGray, semithick] (bus) -| (rb.north);
  \draw[->, cbGray, semithick] (bus) -| (rc.north);

  \draw[->, cbOrange, ultra thick] (ra.east) --
    node[above=2pt, font=\scriptsize\bfseries, text=cbOrange] {Fast $\mathbf{F}_{AB}$}
    node[below=2pt, font=\scriptsize, text=cbOrange!85!black, align=center] {Reset each\\[-2pt]episode} (rb.west);

  \draw[->, cbGreen, ultra thick] (rb.east) --
    node[above=2pt, font=\scriptsize\bfseries, text=cbGreen] {Slow $\mathbf{S}_{BC}$}
    node[below=2pt, font=\scriptsize, text=cbGreen!85!black, align=center] {Update from\\[-2pt]feedback} (rc.west);

  \draw[->, cbBlue, thick] (rc.east) --
    node[above=1.5pt, font=\scriptsize, text=cbBlue] {$\mathbf{U}\mathbf{m}_C$} (head.west);

  \draw[->, cbBlue, dashed, thick, rounded corners=3pt]
    (rc.south) -- (8.82, -0.56) --
    node[below=1pt, font=\scriptsize, text=cbBlue] {Pass state probabilities to the next hop}
    (4.18, -0.56) -- (rb.south);

  \draw[draw=cbBlue!55, thick, rounded corners=3pt, fill=cbLightBg] (13.10,-0.84) rectangle (18.52,3.06);
  \node[font=\small\bfseries, text=cbBlue] at (15.81,2.65) {Three-hop exact match};
  \node[font=\footnotesize] at (15.81,2.13) {New phrasing, 512 episodes per model};
  \node at (15.81,0.92) {%
    \begin{tabular}{lrr}
    \toprule
    & \textbf{HeCo} & \textbf{Prompt}\\
    \midrule
    Dense & \textbf{43.73\%} & 0.27\%\\
    MoE & \textbf{94.15\%} & 0.00\%\\
    \bottomrule
    \end{tabular}};
  \node[font=\footnotesize] at (15.81,-0.48) {Prompt output limit: 160 tokens};
\end{tikzpicture}%
}
\caption{HeCo writes episode-specific bindings to fast memory ($\mathbf{F}_{AB}$) and reusable transition operators to slow memory ($\mathbf{S}_{BC}$) outside a frozen backbone. The dashed arrow passes predicted state probabilities to the next hop; the inset reports six-checkpoint three-step exact match on held-out phrasing ($512$ episodes per backbone), where $160$-token native prompts hit the output limit on nearly every query.}
\label{fig:arch}
\end{figure}

Prior behavioral and mechanistic studies examine state tracking primarily through end-to-end text generation, probing entity updates across English discourse \citep{kim2023entity} or tracing internal finite-state circuits active when Transformers generate intermediate steps \citep{zhang2025finite}. Neural memory architectures likewise place state along different pathways: LongMem retrieves cached representations of earlier text through a frozen encoder and trained side network \citep{wang2023augmenting}, whereas Gated DeltaNet updates an associative matrix inside recurrent backbone layers \citep{yang2025gated}. Because final-answer accuracy conflates binding errors with operator errors, isolating their respective contributions requires intervening on one memory while holding the other---and the backbone---fixed. This raises a direct architectural question: with pretrained weights held strictly frozen, can separating transient bindings from reusable operators onto distinct external pathways support single-token multi-hop composition and feedback-driven rule revision through one fixed interface?

We address this question with \textbf{HeCo}, a parallel fast--slow Hebbian co-processor attached between the final normalization layer and vocabulary head of dense ($4.63\text{B}$) and mixture-of-experts (MoE, $25.23\text{B}$) Gemma~4 models \citep{gemmateam2026gemma4} (Figure~\ref{fig:arch}). Fast memory writes episode-local entity--state bindings via equal-weight outer products and resets between episodes, while slow memory maintains four $16\times 16$ transition operators ($4\text{ KiB}$) updated across episodes by averaging centered state--target associations. The surrounding external interface is trained once by gradient descent on single-step examples; at test time, it executes multi-step chains by passing an eight-state probability mixture from each hop to the next (\emph{soft-value re-anchoring}) and emitting a single unmasked answer token. Once trained, the fixed interface allows independent causal interventions on episodic bindings and slow operators.

\paragraph{Findings.}
\begin{enumerate}
  \item \textbf{Separating episodic bindings from reusable operators.} On held-out symbolic episodes, replacing fast memory with another episode's bindings reduces single-step accuracy from $100\%$ to $12.32\%$ on both backbones; conversely, rebuilding cleared slow operators from paired feedback restores $100\%$ without an optimizer, compared with $25.63\%$ (Dense) and $15.58\%$ (MoE) under shuffled targets (Proposition~\ref{prop:geometry}, Section~\ref{sec:study1}).
  \item \textbf{Composing rules learned from single steps.} Trained solely on single-hop supervision, HeCo and a matched-capacity gradient bank average $63.00\%$ vs.\ $59.50\%$ on three-seed Dense development episodes and $95.83\%$ vs.\ $96.79\%$ on MoE; on $512$ post-freeze episodes per backbone with new names and a held-out phrasing, single-token HeCo exceeds preselected $160$-token native prompts by $+43.47$ and $+94.15$ percentage points (Section~\ref{sec:study2}).
  \item \textbf{Adapting to unannounced rule switches.} Under fixed-port online streams, step-$1/8$ local averaging reaches the recovery threshold across every stream and write-noise condition on both backbones without an optimizer, while an online gradient bank also recovers throughout and attains higher steady-state and cumulative accuracy (Propositions~\ref{prop:ema}--\ref{prop:step} and~\ref{prop:delta_contraction}, Section~\ref{sec:study3a}).
  \item \textbf{Preserving ordinary generation without a support set.} With norm-scaled readout and no support set, all six checkpoints per backbone reproduce native $16$-token greedy prefixes across all $320$ GSM8K problems ($0/320$ changes) and keep maximum checkpoint-mean WikiText-103 $\Delta\mathrm{NLL}$ within $+8.56\times 10^{-6}$ (Proposition~\ref{prop:readout}, Corollary~\ref{cor:trajectory}, Section~\ref{sec:study3b}).
\end{enumerate}

% ============================================================
% 2. Related Work (Self-contained conceptual terminology)
% ============================================================
\section{Related Work}
\label{sec:related}

\subsection{Complementary Learning Systems and Synaptic Plasticity}
Complementary Learning Systems (CLS) theory pairs rapid hippocampal encoding of individual episodes with gradual neocortical extraction of shared structure across experiences \citep{mcclelland1995there,kumaran2016what}. Biophysical models of synaptic plasticity formalize how local correlation rules and cascaded timescales balance responsiveness against retention \citep{hebb1949organization,bi1998synaptic,fusi2005cascade}, while synaptic tagging-and-capture and memory reconsolidation show that transient traces trigger lasting updates selectively under persistent salience \citep{frey1997synaptic,nader2000fear}. Similar trade-offs arise in deep networks, where direct weight editing perturbs entailed facts \citep{cohen2024evaluating} and continual gradient updates erode plasticity over long horizons \citep{dohare2024loss}. HeCo operationalizes this fast--slow division outside a frozen language model by assigning episode bindings and reusable operators to separate directed edges.

\subsection{In-Backbone Fast Weights, Delta Rules, and Test-Time Memorization}
Associative fast weights and linear attention represent sequence history as outer-product state matrices \citep{ba2016using,schlag2021linear}, and higher-order tensor products extend this mechanism to relational chaining \citep{schlag2018reason}. Subsequent architectures sharpen retention by replacing pure outer products with error-correcting updates: DeltaNet applies the delta rule across sequence length \citep{yang2024parallelizing}, Gated DeltaNet pairs delta updates with data-dependent forget gates \citep{yang2025gated}, and Infini-attention embeds compressive associative memory inside attention blocks \citep{munkhdalai2024leave}. Related test-time memorization frameworks---including TTT \citep{sun2025learning}, TTT-E2E \citep{tandon2025ttte2e}, Titans \citep{behrouz2025titans}, MIRAS \citep{behrouz2025miras}, and Nested Learning \citep{behrouz2025nested}---cast internal sequence layers as online optimization modules operating across multiple update frequencies. HeCo attaches a compact co-processor to a frozen checkpoint and confines feedback-driven updates to an external operator bank.

\begin{table}[!t]
\centering
\caption{Design choices across representative memory and adaptation paradigms. The HeCo column summarizes the architectural properties and empirical measurements established in this paper.}
\label{tab:paradigm}
\scriptsize
\setlength{\tabcolsep}{3.6pt}
\begin{tabularx}{\linewidth}{@{}>{\raggedright\arraybackslash}p{.155\linewidth}YYYY@{}}
\toprule
\textbf{Dimension} & \textbf{Prompting / RAG} \citep{wei2022chain,lewis2020retrieval} & \textbf{In-Backbone Test-Time Memory} \citep{yang2025gated,tandon2025ttte2e,behrouz2025titans,behrouz2025nested} & \textbf{External Declarative / Guarded Editing} \citep{das2024larimar,wang2025mplus,pan2026complementary,fang2025alphaedit} & \textbf{HeCo: Fast--Slow Co-Processor (Ours)} \\
\midrule
Backbone modification & None; evidence supplied as input text & Redesigned internal layers / pretraining or weight updates & Internal latent pools, masked LoRAs, or null-space layer edits (except Larimar) & \textbf{0\% backbone layers modified}; parallel between RMSNorm \& \texttt{lm\_head} \\
\addlinespace[2pt]
Primary memory target & Prompt context / retrieved passages & Sequence hidden states / MLP test-time weights & Static declarative facts \& episodic recall & \textbf{Separated episodic outer-product bindings + $4\text{ KiB}$ executable operators} \\
\addlinespace[2pt]
Multi-hop execution & Autoregressive CoT decoding at each step & Recurrent layer pass or autoregressive CoT & Fact retrieval or editing followed by decoding & Soft-value re-anchoring over $4\text{ KiB}$ slow bank; \textbf{1 final output token} \\
\addlinespace[2pt]
Abrupt rule shift & Rewrite prompt / swap retrieval index & Continual recurrence or test-time gradients & Fact edit / replay fine-tuning into base weights & \textbf{Optimizer-free local covariance EMA} ($32/32$ local recovery at step $1/8$) \\
\addlinespace[2pt]
Effect on native output & Prompt-dependent & Depends on recurrent state and readout & Null-space projection or replay regularization & Norm-scaled support-free readout: \textbf{logit bound, 0/320 GSM8K prefixes changed} \\
\bottomrule
\end{tabularx}
\end{table}

\subsection{External Memory, Episodic CLS, and Guarded Editing for Frozen LLMs}
Several recent approaches augment frozen or lightly adapted language models with external storage or constrained updates (Table~\ref{tab:paradigm}). LongMem retrieves cached key--value representations of long contexts \citep{wang2023augmenting}, while Larimar pairs a frozen decoder with a Gaussian episodic memory for one-shot factual writes and selective forgetting \citep{das2024larimar}. MemoryLLM and M+ maintain updatable pools of latent memory tokens inside Transformer layers \citep{wang2024memoryllm,wang2025mplus}, Pan et al.\ encode episodes in sparse masked LoRA adapters consolidated into base weights via replay \citep{pan2026complementary}, and AlphaEdit restricts weight edits to the null space of preserved factual keys \citep{fang2025alphaedit}. Unlike declarative or replay-based stores, HeCo separates episode-reset bindings from a $4\text{ KiB}$ bank of executable transition operators that fold linearly into fixed edge weights (Section~\ref{sec:study1}) and scale down automatically when no support set is provided (Section~\ref{sec:study3b}).

\subsection{Representation Anisotropy, Massive Activations, and Whitening}
Contextualized language-model embeddings often concentrate within a narrow cone \citep{ethayarajh2019contextual}, motivating post-hoc linear whitening on sentence-similarity tasks \citep{su2021whitening}, while delimiter and initial tokens carry large nearly constant activations \citep{sun2024massive}. For an outer-product associative memory, such shared directions are directly harmful because common-mode energy saturates the Frobenius norm cap before item-specific contrasts can be resolved. Section~\ref{sec:theory} characterizes this rank-$1$ collapse for equicorrelated inputs and proves the unique Procrustes optimality of Polar/ZCA whitening on the centered subspace, and Sections~\ref{sec:study1}--\ref{sec:study2} connect these predictions to norm-clipping counts and fixed-checkpoint feature interventions.

% ============================================================
% 3. Problem Formulation and Proposed Method
% ============================================================
\section{Problem Formulation and Proposed Method}
\label{sec:method}

\subsection{Compositional State-Tracking Formulation and Bayes Ceilings}
Let a frozen autoregressive LLM map final-RMSNorm hidden vectors $\mathbf{h}\in\mathbb{R}^H$ ($H=1536$ Dense, $H=2816$ MoE) through a bias-free vocabulary head $\mathbf{W}_{\mathrm{head}}\in\mathbb{R}^{V\times H}$ ($V=262{,}144$) and soft-capping $\phi(z)=30\tanh(z/30)$ to full-vocabulary logits $\bm{\ell}=\phi(\mathbf{W}_{\mathrm{head}}\mathbf{h})$. To obtain exact information-theoretic ceilings, zero-overlap splits, and clean causal interventions, we formulate a controlled compositional state-tracking task over discrete states $\mathcal{S}=\{0,\dots,7\}$ and four transition operators $\mathcal{O}=\{\mathrm{op}_0,\dots,\mathrm{op}_3\}$. Each episode provides:
\begin{itemize}
  \item \textbf{Episode-local support set} $\mathcal{D}_{\mathrm{sup}}=\{(K_i,v_i)\}_{i=1}^M$ ($M=8$ by default, tested across $M\in\{4,6,8\}$), binding entity keys to initial states independently every episode.
  \item \textbf{Multi-hop queries} $(K_{i_q}, O_{q,1},\dots,O_{q,k})$ ($Q=8$ queries/episode) evolving from $y_q^{(0)}=v_{i_q}$ via $y_q^{(s)}=\pi_{O_{q,s}}(y_q^{(s-1)})$ ($s=1,\dots,k$) to final target $Y_q=y_q^{(k)}$. Online streams arrive in batches of $B_{\mathrm{ep}}=16$ single-hop episodes ($128$ queries) per commit step, evaluated strictly \emph{pre-update} before ground-truth feedback arrives. Non-stationary streams traverse $A_1 \to B \to A_2$ without shift indicators, where rule set $A$ applies modulo-$8$ shifts $\{0,1,2,3\}$ and non-commutative rule set $B$ satisfies $\pi_{B,j}(v)\neq\pi_{A,j}(v)$ for every $(j,v)$.
\end{itemize}

For any predictor $Q(\cdot\mid\mathcal{I})$ placing probability mass $p_{\mathcal{S}}(\mathcal{I})=\sum_{y=0}^7 Q(y\mid\mathcal{I})>0$ on the eight digit tokens, KL non-negativity yields $\mathbb{E}[-\ln Q(Y\mid\mathcal{I})]\ge\mathcal{H}(Y\mid\mathcal{I})+\mathbb{E}[-\ln p_{\mathcal{S}}(\mathcal{I})]$ (Appendix~\ref{app:bayes}), giving four exact reference anchors: (i)~unknown initial state: accuracy $1/8 = 12.50\%$, NLL $\ge \ln 8 \approx 2.0794$; (ii)~known initial state, hidden 1-hop operator: accuracy $1/4 = 25.00\%$, NLL $\ge \ln 4 \approx 1.3863$; (iii)~known initial state and rule bank, hidden 3-hop chain (Study~II): exact Bayes ceiling \textbf{$7/32 = 21.875\%$}, conditional entropy $1.9055\text{ nat}$ (Appendix~\ref{app:bayes}); and (iv)~full table with a supplied chain, $100.00\%$ (because the four static cyclic shifts commute, a symbolic lookup table over the $32$ single-step training transitions resolves all $4{,}096$ post-freeze queries per backbone).

\subsection{Parameter-Free Representation Conditioning}
\label{sec:whitening}
To eliminate short-field common-mode dominance and chat-delimiter decorrelation using strictly visible public fields within each episode (with scalar norm restoration calibrated once on training inputs; zero labels and zero cross-episode test statistics), we apply track-specific per-episode conditioning:
\begin{itemize}
  \item \textbf{Symbolic conditioning (Study~I):} Subtract category means separately across keys, values, and operators, restoring original category average norm.
  \item \textbf{Dense-\texttt{r8} natural-language pipeline (Studies~II--III, frozen pipeline \texttt{r8}):} Encode short fields with the chat template; within each episode center the $M\times H$ visible field matrix, row-$L_2$-normalize, re-center, and restore calibrated norm, paired with $\mathbf{I}_8$ digit-port Gram regularization during static training.
  \item \textbf{MoE-\texttt{r11} natural-language pipeline (Studies~II--III, frozen pipeline \texttt{r11}):} Strip chat control tokens (BOS-prefixed plain text aligned with query phrasing) and apply per-episode \textbf{Polar/ZCA equiangular whitening}: compute the thin SVD $\mathbf{X}_c = \mathbf{Q}_{\mathrm{L},r_c}\bm{\Lambda}_{r_c}\mathbf{Q}_{\mathrm{R},r_c}^\top$ of the centered visible field matrix $\mathbf{X}_c=\mathbf{P}_{\mathbf{1}^\perp}\mathbf{X}\in\mathbb{R}^{M\times H}$ retaining singular values $>10^{-6}\lambda_1$, form the polar factor $\widehat{\mathbf{X}}_c = \mathbf{Q}_{\mathrm{L},r_c}\mathbf{Q}_{\mathrm{R},r_c}^\top$, re-center, and restore episode-proportional norm via the training raw-to-centered norm ratio.
\end{itemize}

\subsection{Parallel Three-Region Co-Processor and Edge-Separated Plasticity}
Regions $j\in\{A,B,C\}$ are three isomorphic $2$-layer Transformer blocks \citep{vaswani2017attention} with $(d, d_{\mathrm{ffn}}, r, J)=(128, 512, 16, 4)$ ($4$ attention heads) and input projections $\mathbf{P}_j\in\mathbb{R}^{d\times H}$. Directed edges across the six ordered region pairs $(i,j)$ ($i\neq j$) communicate over $r=16$-dimensional $L_2$-normalized \textbf{dual ports} $\mathbf{a}_i=\mathbf{R}_i\mathbf{z}_i/\max(\|\mathbf{R}_i\mathbf{z}_i\|_2,\varepsilon)\in\mathbb{R}^{16}$ and $\mathbf{b}_j\in\mathbb{R}^{16}$ ($\varepsilon=10^{-6}$), where sender/receiver maps $\mathbf{R}_j\in\mathbb{R}^{r\times d}$ and $\mathbf{D}_j\in\mathbb{R}^{d\times r}$ are initialized via signed QR decomposition so $\mathbf{R}_j^{(0)}\mathbf{D}_j^{(0)}=\mathbf{I}_{16}$, with base matrices $\mathbf{W}_{ij}\in\mathbb{R}^{r\times r}$ and bias-free readout $\mathbf{U}\in\mathbb{R}^{H\times d}$. Let $s_{\mathrm{msg}}=2\sqrt{2}$, $f_{\mathrm{cap}}=2.0$, and $\operatorname{cap}_R(\mathbf{X})=\mathbf{X}\min(1, R/\|\mathbf{X}\|_F)$ ($\mathbf{0}\mapsto\mathbf{0}$). On hop~$1$, Region~A maps queried entity key $K_{i_q}$ to $\mathbf{a}_A$ and reads fast memory $A\to B$ into Region~B; Region~C then applies softmax operator router $\bm{\omega}(O_{q,s})\in\Delta^3$ over $B\to C$ and injects a residual before \texttt{lm\_head} (Algorithm~\ref{alg:heco}):
\begin{align}
\mathbf{M}_{AB} &= \operatorname{cap}_{f_{\mathrm{cap}}}\!\big(\mathbf{W}_{AB} + \mathbf{F}_{AB}\big),\qquad
\mathbf{u}_B^{(1)} = \mathbf{P}_B\mathbf{h}_{\mathrm{query}}^{\mathrm{frozen}} + s_{\mathrm{msg}}\mathbf{D}_B\mathbf{M}_{AB}\mathbf{a}_A, \label{eq:ab_read}\\
\mathbf{M}_{BC}^{(s)} &= \operatorname{cap}_{f_{\mathrm{cap}}}\!\left(\mathbf{W}_{BC} + \sum_{b=0}^{J-1} \omega_b(O_{q,s})\mathbf{S}_{BC}[b]\right),\quad
\mathbf{h}_{\mathrm{task}}^{(s)} = \mathbf{h}_{\mathrm{query}}^{\mathrm{frozen}} + \alpha_{\mathrm{read}}\,\mathbf{U}\big(s_{\mathrm{msg}}\mathbf{D}_C\mathbf{M}_{BC}^{(s)}\mathbf{a}_B^{(s)}\big),
\label{eq:readout}
\end{align}
where $\alpha_{\mathrm{read}}=1$ when $\mathcal{D}_{\mathrm{sup}}\neq\varnothing$, and \textbf{norm-scaled readout} sets $\alpha_{\mathrm{read}}=\alpha_{\mathrm{bridge}}\triangleq\|\mathbf{W}_{AB}\|_F/(H f_{\mathrm{cap}})$ ($\sim 10^{-5}$--$10^{-4}$) when $\mathcal{D}_{\mathrm{sup}}=\varnothing$ ($\mathbf{F}_{AB}=\mathbf{0}$, $\mathbf{S}_{BC}$ read-only, $\mathbf{u}_B^{(1)}=\mathbf{P}_B\mathbf{h}_{\mathrm{query}}^{\mathrm{frozen}}$). For multi-hop chains ($k>1$), intermediate hops $s\in\{1,\dots,k-1\}$ execute \textbf{soft-value re-anchoring}: computing digit probabilities $\hat{\mathbf{p}}^{(s)}=\operatorname{softmax}(\bm{\ell}_{\mathcal{S}}^{(s)})\in\Delta^7$ from $\bm{\ell}^{(s)}=\phi(\mathbf{W}_{\mathrm{head}}\mathbf{h}_{\mathrm{task}}^{(s)})$ and feeding conditioned state mixture $\mathbf{u}_B^{(s+1)}=\mathbf{P}_B\sum_{v=0}^7 \hat{p}_v^{(s)}\tilde{\mathbf{h}}_v^{\mathrm{val}}$ into Region~B; final hop $k$ emits $\arg\max_{v\in\mathcal{V}}\ell_v^{(k)}$.

\paragraph{Fast Episodic Memory ($\mathbf{F}_{AB}, \mathbf{F}_{BA}$).}
Cleared every episode, each support pair $(K_i,v_i)$ executes two equal-weight outer-product write rounds ($\ell\in\{0,1\}$, item-outer order) on $A\to B$ (with support-phase $B\to A$ swapping ports):
\begin{equation}
\mathbf{F}_{AB} \leftarrow \operatorname{cap}_{2.0}\!\big(\mathbf{F}_{AB} + \eta_f \mathbf{b}_B^{(\ell)}\mathbf{a}_A^{(\ell)\top}\big),\qquad \eta_f = \frac{1}{2\sqrt{8}} \approx 0.1768.
\label{eq:fast}
\end{equation}

\paragraph{Slow Operator Memory ($\mathbf{S}_{BC}$).}
Over batches of $B_{\mathrm{ep}}=16$ single-hop episodes ($Q=8$ queries/episode), query $(e,q)$ yields relay vector $\mathbf{a}_{B,e,q}$ and target receiver vector $\mathbf{b}_{C,e,q}^{\mathrm{tgt}}$ via the shared value projection. Leave-two-out centering subtracts batch means over the $14$ episodes excluding $e$ and cyclic neighbor $e''=(e\bmod B_{\mathrm{ep}})+1$, with confidence weights $\mu_e=(1+\bar{p}_e)/2$ during static interface training ($\bar{p}_e$: episode-$e$ mean target-digit probability) and $\mu_e=1$ in online streams:
\begin{align}
\widetilde{\Delta\mathbf{S}}_t[j]
 &= \frac{8\sqrt{2}}{B_{\mathrm{ep}}}\sum_{e=1}^{B_{\mathrm{ep}}}\frac{\mu_e}{8}\sum_{q=1}^{8}\omega_j(O_{e,q})
 \big(\mathbf{b}_{C,e,q}^{\mathrm{tgt}}-\bar{\mathbf{b}}_{C,-(e,e'')}\big)
 \big(\mathbf{a}_{B,e,q}-\bar{\mathbf{a}}_{B,-(e,e'')}\big)^{\top}, \label{eq:slow_cand}\\
\widehat{\Delta\mathbf{S}}_t[j] &= \operatorname{cap}_{c_S}\!\big(\widetilde{\Delta\mathbf{S}}_t[j]\big),\qquad
\mathbf{S}_{BC,t+1}[j] = \operatorname{cap}_{c_S}\!\big((1-\eta_S)\mathbf{S}_{BC,t}[j] + \eta_S \widehat{\Delta\mathbf{S}}_t[j]\big),
\label{eq:slow_ema}
\end{align}
with $c_S=1.0$ and static training step $\eta_S=1/32$. Active $\mathbf{S}_{BC}\in\mathbb{R}^{4\times 16\times 16}$ occupies $4\text{ KiB}$ FP32 ($24\text{ KiB}$ across all six directed edges) with $0\text{ B}$ optimizer momentum. AdamW \citep{loshchilov2019decoupled} trains only the $1.99\text{M}$ (Dense) or $2.64\text{M}$ (MoE) interface parameters without backpropagating task loss through $\mathbf{S}_{BC}$ (Appendix~\ref{app:implementation}).

\begin{table}[!t]
\centering
\footnotesize
\begin{tabularx}{\linewidth}{@{}X@{}}
\toprule
\refstepcounter{algocf}\label{alg:heco}\textbf{Algorithm~\thealgocf:} HeCo Episode Execution and Online Slow-Operator Consolidation \\
\midrule
\textbf{Input:} Frozen LLM $(\text{Backbone}, \mathbf{W}_{\mathrm{head}})$; support set $\mathcal{D}_{\mathrm{sup}}$ (or $\varnothing$); query $(K_{i_q}, O_{q,1},\dots,O_{q,k})$; slow bank $\mathbf{S}_{BC}$. \\
1: \textbf{if} $\mathcal{D}_{\mathrm{sup}} = \varnothing$ \textbf{then} set $\mathbf{F}_{AB}\leftarrow\mathbf{0}$, $\alpha_{\mathrm{read}}\leftarrow\alpha_{\mathrm{bridge}}$, $\mathbf{u}_B^{(1)}\leftarrow\mathbf{P}_B\mathbf{h}_{\mathrm{query}}^{\mathrm{frozen}}$ \hfill\textcolor{cbGray}{$\triangleright$ Support-free mode ($\mathbf{S}_{BC}$ read-only)} \\
2: \textbf{else} condition visible episode fields via Section~\ref{sec:whitening} \hfill\textcolor{cbGray}{$\triangleright$ Zero labels or cross-episode test stats used} \\
3: \hspace{1.2em} Reset $\mathbf{F}_{AB}\leftarrow\mathbf{0}$, $\alpha_{\mathrm{read}}\leftarrow 1$; write $\mathcal{D}_{\mathrm{sup}}$ for $2$ item-outer rounds via Eq.~\eqref{eq:fast}; compute $\mathbf{u}_B^{(1)}$ via Eq.~\eqref{eq:ab_read}. \\
4: \textbf{for} hop $s = 1, \dots, k$ \textbf{do} \\
5: \hspace{1.2em} Route $\bm{\omega}(O_{q,s})$, compute $\mathbf{h}_{\mathrm{task}}^{(s)}$ via Eq.~\eqref{eq:readout}, and evaluate logits $\bm{\ell}^{(s)} = \phi(\mathbf{W}_{\mathrm{head}}\mathbf{h}_{\mathrm{task}}^{(s)})$. \\
6: \hspace{1.2em} \textbf{if} $s < k$ \textbf{then} $\hat{\mathbf{p}}^{(s)}\leftarrow\operatorname{softmax}(\bm{\ell}_{\mathcal{S}}^{(s)})$;\; $\mathbf{u}_B^{(s+1)}\leftarrow\mathbf{P}_B\sum_{v=0}^7 \hat{p}_v^{(s)}\tilde{\mathbf{h}}_v^{\mathrm{val}}$ \hfill\textcolor{cbGray}{$\triangleright$ Soft-value re-anchoring} \\
7: \textbf{Output} single final-hop token $\hat{Y}_q = \arg\max_{v\in\mathcal{V}} \ell_v^{(k)}$ \hfill\textcolor{cbGray}{$\triangleright$ Scored strictly pre-update in online streams} \\
8: \textbf{Online Consolidation (when feedback batch $\{y_{e,q}\}_{e=1}^{B_{\mathrm{ep}}}$ arrives):} Update $\mathbf{S}_{BC}$ via Eqs.~\eqref{eq:slow_cand}--\eqref{eq:slow_ema} ($0$ backprop). \\
\bottomrule
\end{tabularx}
\end{table}

% ============================================================
% 4. Theoretical Analysis (All 5 Core Propositions + Corollary 1)
% ============================================================
\section{Theoretical Analysis}
\label{sec:theory}

We establish four sets of closed-form guarantees governing representation conditioning, non-stationary EMA consolidation, support-free backbone preservation, and local Delta contraction vs.\ centered outer products. Complete proofs appear in Appendix~\ref{app:proofs}.

\subsection{Anisotropy Collapse and Unique Procrustes Optimality of Polar/ZCA}

\begin{proposition}[Anisotropy Rank-$1$ Collapse, Unique Polar Procrustes Optimality, and Fast-Memory SNR]
\label{prop:geometry}
Let $\mathbf{K},\mathbf{V}\in\mathbb{R}^{M\times H}$ ($H\ge M-1$) be equicorrelated unit key and value matrices with Gram matrices $\mathbf{G}_K=(1-\bar{c})\mathbf{I}_M+\bar{c}\mathbf{1}_M\mathbf{1}_M^\top$ and $\mathbf{G}_V=(1-\bar{c}_v)\mathbf{I}_M+\bar{c}_v\mathbf{1}_M\mathbf{1}_M^\top$ ($\bar{c},\bar{c}_v\in[-\frac{1}{M-1},1)$), and let $\mathbf{F}_{\mathrm{eq}} = M^{-1/2}\mathbf{V}^\top\mathbf{K}$ be the unclipped equal-weight outer-product memory (combining two writes of weight $\eta_f=(2\sqrt{M})^{-1}$ per item). Then:
\begin{enumerate}
  \item \textbf{Spectrum of the equal-weight memory:} Write $g_\parallel(c)=1+(M-1)c$ and $g_\perp(c)=1-c$. The common direction and the $M-1$ contrast directions contribute squared singular values
  \begin{equation}
  s_\parallel^2=\frac{g_\parallel(\bar c)g_\parallel(\bar c_v)}{M},\qquad
  s_\perp^2=\frac{g_\perp(\bar c)g_\perp(\bar c_v)}{M},\qquad
  \|\mathbf{F}_{\mathrm{eq}}\|_F^2=1+(M-1)\bar c\bar c_v .
  \label{eq:aniso_norm}
  \end{equation}
  The condition number of $\mathbf{G}_K$ equals $\max\{g_\parallel(\bar c),g_\perp(\bar c)\}/\min\{g_\parallel(\bar c),g_\perp(\bar c)\}$ (infinite when the smaller eigenvalue vanishes). When $\bar c,\bar c_v>0$, the common mode dominates; at $\bar c=-1/(M-1)$, it vanishes identically. Radial clipping $\operatorname{cap}_{f_{\mathrm{cap}}}$ scales all singular values by a common factor.
  \item \textbf{Unique Procrustes optimality of Polar/ZCA whitening:} Whenever $\mathrm{rank}(\mathbf{X}_c)=M-1$ and $\lambda_{M-1}/\lambda_1 > 10^{-6}$, $\widehat{\mathbf{X}}_c = \mathbf{Q}_{\mathrm{L},M-1}\mathbf{Q}_{\mathrm{R},M-1}^\top$ satisfies $\widehat{\mathbf{X}}_c\widehat{\mathbf{X}}_c^\top = \mathbf{P}_{\mathbf{1}^\perp} \triangleq \mathbf{I}_M - \frac{1}{M}\mathbf{1}_M\mathbf{1}_M^\top$ (exact equiangular cosine $-1/(M-1)$ and condition number $1$ on $\mathbf{1}_M^\perp$), and is the \emph{unique} minimizer of $\|\mathbf{Z}-\mathbf{X}_c\|_F$ over all centered equiangular frames $\mathcal{F}=\{\mathbf{Z}\in\mathbb{R}^{M\times H}:\mathbf{Z}\mathbf{Z}^\top=\mathbf{P}_{\mathbf{1}^\perp}\}$.
  \item \textbf{Fast-memory readout SNR:} For unit centered equiangular keys ($\bar{c}=-1/(M-1)$) and centered values ($\sum_{i=1}^M\mathbf{b}_i=\mathbf{0}$), $\mathbf{F}_{\mathrm{eq}}\mathbf{a}_i = \frac{\sqrt{M}}{M-1}\mathbf{b}_i$ achieves exact zero crosstalk. For independent zero-mean isotropic unit keys in $\mathbb{R}^r$ independent of unit values under $2$-round writing, equal-weight writing attains $\mathrm{SIR}_{\mathrm{eq}} = r/(M-1)$, whereas exponential fast weights with decay $\lambda\in(0,1)$ attain $\mathrm{SIR}_{\mathrm{dec}}^{(1)} = r\frac{\lambda^{4(M-1)}(1-\lambda^4)}{1-\lambda^{4(M-1)}}$ on first-written item~$1$.
\end{enumerate}
\end{proposition}

At $M=8$ and raw short-field correlation $\bar c=\bar c_v=0.942$, Eq.~\eqref{eq:aniso_norm} predicts a Gram condition number of $130.93$, an unclipped norm $\|\mathbf{F}_{\mathrm{eq}}\|_F=2.685$ (crossing $f_{\mathrm{cap}}=2.0$ at $\bar c=\sqrt{3/7}\approx 0.655$), and $99.96\%$ of total energy concentrated in the common mode (Figure~\ref{fig:theory}(a)). By contrast, centered equiangular keys and values ($\bar c=\bar c_v=-1/7$) give $\|\mathbf{F}_{\mathrm{eq}}\|_F=\sqrt{8/7}\approx 1.0690$, matching the calibrated fast-only norm of $1.0661$ with zero clipping events in Section~\ref{sec:study1}. Under the isotropic-key model with $M=8$, $r=16$, and $\lambda=15/16$, equal-weight writing provides a $3.20$-fold first-item signal-to-interference advantage over decaying write weights.

\subsection{Online EMA Dynamics and Abrupt-Shift Step-Size Phase Boundary}
Fix bank $j$ and write $\mathbf{S}_t \equiv \mathbf{S}_{BC,t}[j]$, clipped candidate $\mathbf{D}_t \equiv \widehat{\Delta\mathbf{S}}_t[j]$, and step size $\eta \equiv \eta_S$.

\begin{proposition}[Fixed-Port First-Order EMA Bias--Variance Decomposition]
\label{prop:ema}
Let dual ports be fixed, $\mathbf{S}_0$ be deterministic with $\|\mathbf{S}_0\|_F \le c_S$, and clipped candidates satisfy $\mathbf{D}_t = \mathbf{S}_* + \mathbf{B} + \mathbf{E}_t$ ($\|\mathbf{D}_t\|_F \le c_S$), where $\mathbf{S}_*$ is the target operator, $\mathbf{B}$ is constant bias, and zero-mean noise satisfies $\mathbb{E}\langle\mathbf{E}_i,\mathbf{E}_j\rangle_F = \sigma_E^2 \rho_e^{|i-j|}$ with $\rho_e\in[-1,1]$. For any constant $\eta\in(0,1]$ and $a=1-\eta$, the outer ball projection in Eq.~\eqref{eq:slow_ema} never triggers in real arithmetic, and expected bias and asymptotic variance satisfy
\begin{equation}
\mathbb{E}[\mathbf{S}_t-\mathbf{S}_*] = a^t(\mathbf{S}_0-\mathbf{S}_*) + (1-a^t)\mathbf{B},\qquad
V_\infty = \lim_{t\to\infty}\mathbb{E}\|\mathbf{S}_t-\mathbb{E}[\mathbf{S}_t]\|_F^2 = \sigma_E^2\,\frac{\eta}{2-\eta}\,\frac{1+a\rho_e}{1-a\rho_e}.
\label{eq:ema_bv}
\end{equation}
\end{proposition}

Under uncorrelated step noise ($\rho_e=0$), single-batch overwrite ($\eta=1$), step $1/8$, and step $1/32$ exhibit steady-state variance ratios $1 : 1/15 : 1/63$, requiring $1$, $23$, and $95$ commit steps to attenuate initial-rule error to $5\%$.

\begin{proposition}[Abrupt-Shift Phase Boundary and $\mathcal{H}_{t-1}$-Measurable Optimal Step Size]
\label{prop:step}
Fix $\mathbf{Q}\succ 0$ inducing inner product $\langle\mathbf{U},\mathbf{V}\rangle_{\mathbf{Q}}=\operatorname{tr}(\mathbf{U}\mathbf{Q}\mathbf{V}^\top)$ and norm $\|\cdot\|_{\mathbf{Q}}$. Suppose unclipped EMA has reached pre-shift steady state, pre- and post-shift candidates are unbiased for $\mathbf{T}_{\mathrm{old}}$ and $\mathbf{T}_{\mathrm{new}}$ with independent zero-mean noise of equal energy $\sigma_E^2>0$, and shift energy is $\Delta_{\mathrm{shift}}^2=\|\mathbf{T}_{\mathrm{old}}-\mathbf{T}_{\mathrm{new}}\|_{\mathbf{Q}}^2$. Post-shift risk at step $t\ge 1$ is $R_\eta(t)=(1-\eta)^{2t}\Delta_{\mathrm{shift}}^2 + \frac{\eta}{2-\eta}\sigma_E^2$, and $\eta=1/8$ achieves strictly lower risk than $\eta=1/32$ if and only if
\begin{equation}
\frac{\Delta_{\mathrm{shift}}^2}{\sigma_E^2} > \tau(t) \triangleq \frac{\frac{1}{15} - \frac{1}{63}}{(31/32)^{2t} - (7/8)^{2t}},\qquad t\ge 1.
\label{eq:shift_thresh}
\end{equation}
More generally, with pre-update error $\bm{\Delta}_{\mathrm{prev}}=\mathbf{S}_{t-1}-\mathbf{T}$, step noise $\mathbf{E}_t=\mathbf{D}_t-\mathbf{T}$, and conditional moments $\mathcal{E}_{\mathrm{prev}}=\mathbb{E}[\|\bm{\Delta}_{\mathrm{prev}}\|_{\mathbf{Q}}^2\mid\mathcal{H}_{t-1}]$, $\sigma_E^2=\mathbb{E}[\|\mathbf{E}_t\|_{\mathbf{Q}}^2\mid\mathcal{H}_{t-1}]$, $\kappa_{AE}=\mathbb{E}[\langle\bm{\Delta}_{\mathrm{prev}},\mathbf{E}_t\rangle_{\mathbf{Q}}\mid\mathcal{H}_{t-1}]$, whenever $\mathcal{E}_{\mathrm{prev}}+\sigma_E^2-2\kappa_{AE}>0$ the unique $\mathcal{H}_{t-1}$-measurable step size minimizing single-step risk is $\eta^* = \operatorname{clip}_{[0,1]}\!\big((\mathcal{E}_{\mathrm{prev}}-\kappa_{AE})/(\mathcal{E}_{\mathrm{prev}}+\sigma_E^2-2\kappa_{AE})\big)$.
\end{proposition}

\begin{figure}[!t]
\centering
\resizebox{\linewidth}{!}{%
\begin{tikzpicture}[font=\footnotesize, >=Latex]
  % Left panel: Prop. 1 Anisotropy norm-cap collapse
  \begin{scope}[shift={(0,0)}]
    \draw[draw=cbGray!30, rounded corners=3pt, fill=cbLightBg!50] (-1.15, -0.82) rectangle (7.65, 4.74);
    \node[font=\footnotesize\bfseries, text=cbBlue] at (3.25, 4.38) {(a) Anisotropy Norm-Cap Collapse (Prop.~\ref{prop:geometry})};

    \foreach \yval/\yy in {0.0/0.10, 1.0/1.20, 2.0/2.30, 3.0/3.40} {
      \draw[cbGray!25, thin] (0.20, \yy) -- (6.80, \yy);
      \node[anchor=east, font=\scriptsize] at (0.12, \yy) {\yval};
    }
    \fill[cbRed!10] (0.20, 2.30) rectangle (6.80, 3.55);
    \draw[cbRed, dashed, thick] (0.20, 2.30) -- (6.80, 2.30);
    \node[anchor=south west, font=\scriptsize\bfseries, text=cbRed] at (0.30, 2.34) {Norm-cap clipping zone ($f_{\mathrm{cap}}{=}2.0$)};

    \draw[->, thick, cbGray] (0.20, 0.10) -- (7.05, 0.10) node[right=2pt, font=\scriptsize] {$\bar{c}$};
    \draw[->, thick, cbGray] (0.20, 0.10) -- (0.20, 3.88);
    \node[anchor=west, font=\scriptsize\bfseries, text=cbGray] at (0.28, 3.82) {$\|\mathbf{F}_{\mathrm{eq}}\|_F$};

    \foreach \lbl/\xc in {{-1/7}/0.514, {0.0}/1.30, {0.3}/2.95, {0.65}/4.875, {0.94}/6.481} {
      \draw[cbGray] (\xc, 0.10) -- (\xc, 0.00) node[below=1pt, font=\scriptsize] {\lbl};
    }
    \node[font=\scriptsize, text=cbGray] at (3.55, -0.52) {Within-category pairwise cosine $\bar{c}$ ($M{=}8$)};

    \draw[cbBlue, ultra thick] plot[domain=-0.14286:0.97, samples=65]
      ({0.20 + 5.50*(\x + 0.20)}, {0.10 + 1.10*sqrt(1 + 7*\x*\x)});

    \fill[cbOrange] (4.901, 2.30) circle (2.0pt);
    \node[anchor=north west, font=\scriptsize, text=cbOrange!90!black] at (4.92, 2.22) {$\bar{c}_{\mathrm{cap}}{=}0.655$};

    \fill[cbGreen] (0.514, 1.276) circle (2.4pt);
    \node[anchor=north west, font=\scriptsize\bfseries, text=cbGreen!90!black, align=left] (pz) at (0.86, 0.92) {Equiangular ($\bar{c}{=}-1/7$)\\[-1pt]pred.\ $1.069$ (emp.\ $1.066$)};
    \draw[->, cbGreen!85!black, semithick] (0.94, 0.88) -- (0.56, 1.21);

    \fill[cbRed] (6.481, 3.054) circle (2.4pt);
    \node[anchor=east, font=\scriptsize\bfseries, text=cbRed, align=right] at (6.05, 3.22) {Raw $\bar{c}{=}0.942$: $2.69$\\[-1pt]$99.96\%$ rank-$1$ energy};
    \draw[->, cbRed, semithick] (6.08, 3.16) -- (6.41, 3.07);
  \end{scope}

  % Right panel: Prop. 3 exact phase boundary tau(t)
  \begin{scope}[shift={(9.20,0)}]
    \draw[draw=cbGray!30, rounded corners=3pt, fill=cbLightBg!50] (-1.15, -0.82) rectangle (7.85, 4.74);
    \node[font=\footnotesize\bfseries, text=cbBlue] at (3.35, 4.38) {(b) Shift-Regime Risk Phase Boundary (Prop.~\ref{prop:step})};

    \draw[cbGray!25, thin] (0.20, 0.46) -- (6.80, 0.46);
    \draw[cbGray!25, thin] (0.20, 1.53) -- (6.80, 1.53);
    \draw[cbGray!25, thin] (0.20, 2.25) -- (6.80, 2.25);
    \draw[cbGray!25, thin] (0.20, 3.10) -- (6.80, 3.10);

    \draw[->, thick, cbGray] (0.20, 0.10) -- (7.05, 0.10) node[right=2pt, font=\scriptsize] {$t$};
    \draw[->, thick, cbGray] (0.20, 0.10) -- (0.20, 3.88);
    \node[anchor=west, font=\scriptsize\bfseries, text=cbGray] at (0.28, 3.82) {$\Delta_{\mathrm{shift}}^2/\sigma_E^2$};

    \foreach \k/\xk in {1/0.30, 8/1.03, 16/1.85, 32/3.50, 48/5.15, 64/6.80} {
      \draw[cbGray] (\xk, 0.10) -- (\xk, 0.00) node[below=1pt, font=\scriptsize] {\k};
    }
    \node[font=\scriptsize, text=cbGray] at (3.55, -0.52) {Post-shift update steps $t$};

    \node[anchor=east, font=\scriptsize] at (0.12, 0.46) {$0.1$};
    \node[anchor=east, font=\scriptsize] at (0.12, 1.53) {$0.4$};
    \node[anchor=east, font=\scriptsize] at (0.12, 2.25) {$1.0$};
    \node[anchor=east, font=\scriptsize] at (0.12, 3.10) {$3.0$};

    \def\phasepoints{%
      (0.300,1.295) (0.403,0.882) (0.506,0.689) (0.610,0.585) (0.713,0.529) (0.816,0.501) (0.919,0.493) (1.022,0.498)
      (1.125,0.513) (1.229,0.536) (1.332,0.564) (1.435,0.596) (1.538,0.632) (1.641,0.670) (1.744,0.711) (1.848,0.753)
      (1.951,0.796) (2.054,0.841) (2.157,0.886) (2.260,0.933) (2.363,0.979) (2.467,1.026) (2.570,1.074) (2.673,1.122)
      (2.776,1.170) (2.879,1.218) (2.983,1.267) (3.086,1.316) (3.189,1.364) (3.292,1.413) (3.395,1.462) (3.498,1.511)
      (3.602,1.560) (3.705,1.609) (3.808,1.658) (3.911,1.707) (4.014,1.756) (4.117,1.805) (4.221,1.855) (4.324,1.904)
      (4.427,1.953) (4.530,2.002) (4.633,2.051) (4.737,2.100) (4.840,2.150) (4.943,2.199) (5.046,2.248) (5.149,2.297)
      (5.252,2.346) (5.356,2.396) (5.459,2.445) (5.562,2.494) (5.665,2.543) (5.768,2.592) (5.871,2.642) (5.975,2.691)
      (6.078,2.740) (6.181,2.789) (6.284,2.838) (6.387,2.888) (6.490,2.937) (6.594,2.986) (6.697,3.035) (6.800,3.084)
    }
    \fill[cbOrange!14] plot coordinates {\phasepoints}
      -- (6.80, 3.55) -- (0.30, 3.55) -- cycle;
    \fill[cbGreen!12] plot coordinates {\phasepoints}
      -- (6.80, 0.10) -- (0.30, 0.10) -- cycle;
    \draw[cbBlue, ultra thick] plot coordinates {\phasepoints};

    \foreach \x/\y in {0.30/1.30, 0.61/0.585, 1.85/0.75, 3.50/1.51, 6.80/3.084} {
      \fill[cbBlue] (\x, \y) circle (1.8pt);
    }
    \node[anchor=west, font=\scriptsize, text=cbBlue] at (0.38, 1.44) {$0.29$};
    \node[anchor=south west, font=\scriptsize, text=cbBlue] at (0.64, 0.66) {$0.12$};
    \node[anchor=north, font=\scriptsize, text=cbBlue] at (2.02, 0.60) {$0.15$};
    \node[anchor=south east, font=\scriptsize, text=cbBlue] at (3.40, 1.62) {$0.39$};
    \node[anchor=south east, font=\scriptsize, text=cbBlue] at (6.74, 3.16) {$2.96$};

    \node[font=\scriptsize\bfseries, text=cbOrange!90!black, align=center] at (2.85, 2.92) {$\eta{=}1/8$ achieves lower MSE};
    \node[font=\scriptsize\bfseries, text=cbGreen!90!black, align=center] at (4.85, 0.90) {$\eta{=}1/32$ achieves lower MSE};
  \end{scope}
\end{tikzpicture}%
}
\caption{Predictions for the fast-memory norm and slow-update error. (a) With eight equicorrelated keys and values, the predicted fast-memory norm crosses the cap at $\bar c=\sqrt{3/7}$. (b) Under the independent, unbiased noise assumptions of Proposition~\ref{prop:step}, $\eta=1/8$ has lower mean squared error than $\eta=1/32$ above the curve at update $t$. Below the curve the ordering reverses.}
\label{fig:theory}
\end{figure}
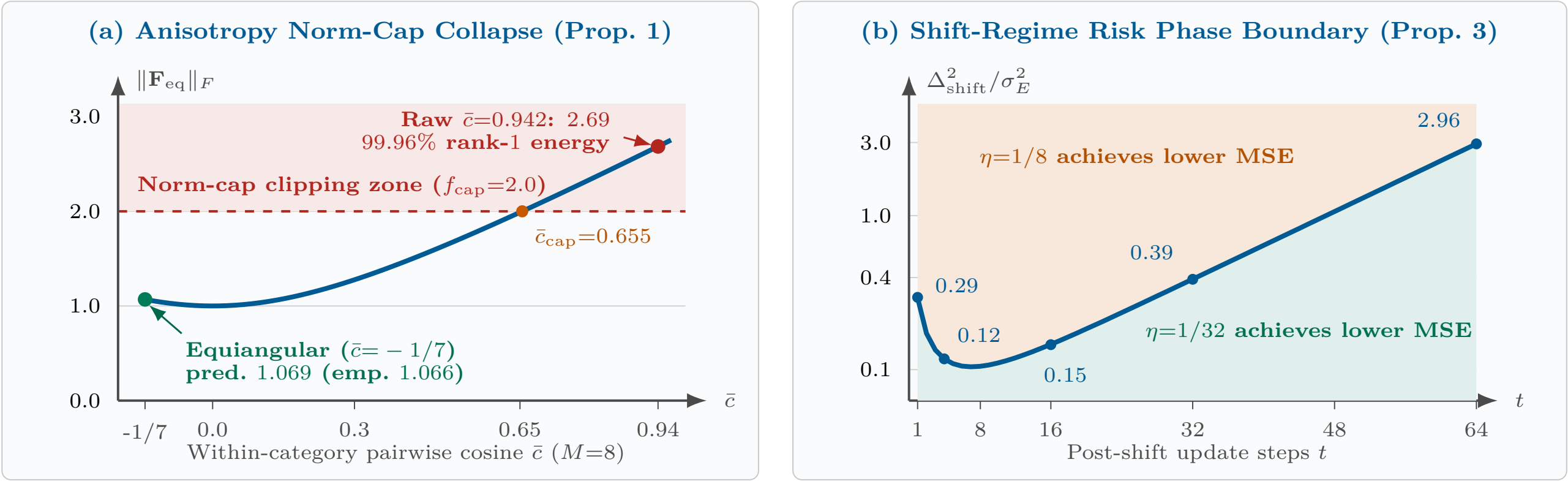

\begin{remark}[Non-Zero Bias and Measurability]
\label{rem:bias_shift}
With nonzero biases $\mathbf{B}_{\mathrm{old}},\mathbf{B}_{\mathrm{new}}$ and noise energies $\sigma_{E,\mathrm{old}}^2,\sigma_{E,\mathrm{new}}^2$, letting $\bm{\Delta}_{\mathrm{eff}}=(\mathbf{T}_{\mathrm{old}}+\mathbf{B}_{\mathrm{old}})-(\mathbf{T}_{\mathrm{new}}+\mathbf{B}_{\mathrm{new}})$ adds $2a^t\langle\bm{\Delta}_{\mathrm{eff}},\mathbf{B}_{\mathrm{new}}\rangle_{\mathbf{Q}}$ to $R_\eta(t)$ (Appendix~\ref{app:proof_ema}); moreover, $\eta^*$ must be $\mathcal{H}_{t-1}$-measurable rather than estimated from the current noisy batch $\mathbf{D}_t$. Under the unbiased, independent-noise assumptions of Proposition~\ref{prop:step}, step $1/8$ achieves lower mean squared error than $1/32$ whenever the shift-to-noise energy ratio exceeds $\tau(t)$, which reaches its minimum $\tau(7)\approx 0.1043$ at step~$7$ (Figure~\ref{fig:theory}(b)).
\end{remark}

\subsection{Support-Free Perturbation Envelope and Greedy Trajectory Invariance}

\begin{proposition}[Input-Independent Real-Arithmetic Perturbation Certificate]
\label{prop:readout}
In support-free mode ($\mathbf{F}_{AB}=\mathbf{0}$, $\mathbf{S}_{BC}$ read-only), assume $\mathbf{D}_C$, $\mathbf{U}$, and $\mathbf{W}_{\mathrm{head}}$ are bias-free, write $\mathbf{M}_b=\mathbf{W}_{BC}+\mathbf{S}_{BC}[b]$, and let $\mathbf{w}_v^\top$ denote row $v$ of $\mathbf{W}_{\mathrm{head}}$. Because $\|\mathbf{a}_B(\mathbf{h})\|_2\le 1$, $\bm{\omega}(\mathbf{h})\in\Delta^3$, and $\phi(z)=30\tanh(z/30)$ is globally $1$-Lipschitz, in exact real arithmetic every hidden vector $\mathbf{h}\in\mathbb{R}^H$ and target token $y\in\mathcal{V}$ satisfy
\begin{align}
&\|\Delta\bm{\ell}(\mathbf{h})\|_\infty \le \varepsilon_{\mathrm{univ}}
 = \alpha_{\mathrm{bridge}}\,s_{\mathrm{msg}}\max_{v\in\mathcal{V}}
 \min\,\Bigl\{\max_{0\le b\le 3}\|\mathbf{w}_v^\top\mathbf{U}\mathbf{D}_C\mathbf{M}_b\|_2,\;
 f_{\mathrm{cap}}\|\mathbf{w}_v^\top\mathbf{U}\mathbf{D}_C\|_2\Bigr\},
\label{eq:univ_bound}\\
&\big|\mathrm{NLL}_{\mathrm{active}}(\mathbf{h};y) - \mathrm{NLL}_{\mathrm{native}}(\mathbf{h};y)\big| \le 2\varepsilon_{\mathrm{univ}}.
\label{eq:nll_bound}
\end{align}
\end{proposition}

\begin{corollary}[Conditional $L$-Step Greedy Trajectory Invariance]
\label{cor:trajectory}
Under Proposition~\ref{prop:readout}, for any prompt whose native $L$-step greedy trajectory satisfies top-$1$ vs.\ top-$2$ logit margin $\ell_{(1),\ell}^{\mathrm{nat}} - \ell_{(2),\ell}^{\mathrm{nat}} > 2\varepsilon_{\mathrm{univ}}$ at every step $\ell\in\{1,\dots,L\}$, the active support-free bridge emits the exact identical $L$-token sequence in real arithmetic.
\end{corollary}

\subsection{Centered Outer-Product Bias vs.\ Local Residual Delta Contraction}
To characterize when fixed-port centered outer products diverge from gradient-based slow updates under neutral base edge $\mathbf{W}_0$, we compare Eqs.~\eqref{eq:slow_cand}--\eqref{eq:slow_ema} against a local residual Delta rule \citep{schlag2021linear,yang2024parallelizing,yang2025gated}.

\begin{proposition}[Centered Outer-Product Bias vs.\ Local Residual Delta-Rule Contraction]
\label{prop:delta_contraction}
Fix bank $j$ with ground-truth relation $\mathbf{b}=\mathbf{M}_*\mathbf{a}+\bm{\zeta}$ atop $\mathbf{W}_0$ ($\mathbf{M}_*=\mathbf{W}_0+\mathbf{S}_*$, $\mathbb{E}[\bm{\zeta}\mid\mathbf{a}]=\mathbf{0}$, $\mathbb{E}\|\bm{\zeta}\|_2^2=\sigma_\zeta^2$). Let $\bar{\mathbf{a}}=\mathbb{E}[\mathbf{a}]$, $\bm{\Sigma}_a=\operatorname{Cov}(\mathbf{a})$, and $\mathbf{C}_a=\mathbb{E}[\mathbf{a}\mathbf{a}^\top]=\bm{\Sigma}_a+\bar{\mathbf{a}}\bar{\mathbf{a}}^\top$ with range $\mathcal{U}=\mathrm{range}(\mathbf{C}_a)$, projector $\mathbf{P}_{\mathcal{U}}$, and minimum positive eigenvalue $\lambda_{\min}^+(\mathbf{C}_a)>0$.
\begin{enumerate}
  \item \textbf{Centered outer-product bias:} For i.i.d.\ episodes, assume routing weight $\omega_j$ has mean $1/4$ and is independent of the centered product in Eq.~\eqref{eq:slow_cand} under the stated bank model. With $\beta_j=2\sqrt{2}$, $\mu_e=1$, and zero episode-mean covariance, the mean slow state under the unclipped updates in Eqs.~\eqref{eq:slow_cand}--\eqref{eq:slow_ema} converges to $\mathbf{S}_{\mathrm{Heb}}^\infty = \beta_j\mathbf{M}_*\bm{\Sigma}_a$, leaving equilibrium bias
  \begin{equation}
  \mathbf{B}_{\mathrm{Heb}} \triangleq \mathbf{S}_{\mathrm{Heb}}^\infty - \mathbf{S}_*
   = \mathbf{S}_*(\beta_j\bm{\Sigma}_a - \mathbf{I}_r) + \beta_j\mathbf{W}_0\bm{\Sigma}_a,
  \label{eq:hebb_bias}
  \end{equation}
  and whenever $\bar{\mathbf{a}}\perp\mathrm{range}(\bm{\Sigma}_a)$ (exact for $\mathbf{I}_8$ digit ports), $\mathbf{S}_{\mathrm{Heb}}^\infty\bar{\mathbf{a}}=\mathbf{0}$, omitting shared offset $\mathbf{S}_*\bar{\mathbf{a}}$.
  \item \textbf{Local residual Delta contraction:} Setting $\mathbf{v}_t = \mathbf{b}_t - \mathbf{W}_0\mathbf{a}_t = \mathbf{S}_*\mathbf{a}_t + \bm{\zeta}_t$ and $\bm{\Delta}_t=\mathbf{S}_t-\mathbf{S}_*$, the unclipped local Delta rule
  \begin{equation}
  \mathbf{S}_{t+1} = \mathbf{S}_t - \eta_t(\mathbf{S}_t\mathbf{a}_t - \mathbf{v}_t)\mathbf{a}_t^\top
  \label{eq:delta_rule}
  \end{equation}
  obeys $\|\bm{\Delta}_{t+1}\|_F^2 = \|\bm{\Delta}_t\|_F^2 - \eta_t(2-\eta_t\|\mathbf{a}_t\|_2^2)\|\bm{\Delta}_t\mathbf{a}_t\|_2^2$ when $\bm{\zeta}_t=\mathbf{0}$. For i.i.d.\ pairs $(\mathbf{a}_t,\bm{\zeta}_t)$ independent of the initial state, unit inputs, and constant $\eta\in(0,2)$, $\mathbb{E}[\bm{\Delta}_t]\mathbf{P}_{\mathcal{U}} = \bm{\Delta}_0(\mathbf{I}_r-\eta\mathbf{C}_a)^t\mathbf{P}_{\mathcal{U}}\to\mathbf{0}$ (eliminating both covariance bias and offset blindness), and
  \begin{equation}
  \mathbb{E}\|\bm{\Delta}_t\mathbf{P}_{\mathcal{U}}\|_F^2
   \le \big(1 - \eta(2-\eta)\lambda_{\min}^+(\mathbf{C}_a)\big)^t\|\bm{\Delta}_0\mathbf{P}_{\mathcal{U}}\|_F^2
   + \frac{\eta\,\sigma_\zeta^2}{(2-\eta)\lambda_{\min}^+(\mathbf{C}_a)}.
  \label{eq:delta_mse}
  \end{equation}
\end{enumerate}
\end{proposition}

% ============================================================
% 5. Experiments (Explicit RQ1-RQ4 Signposting)
% ============================================================
\section{Experiments}
\label{sec:experiments}

We organize our empirical evaluation around four research questions:
\textbf{RQ1}~(Section~\ref{sec:study1}): How does within-episode conditioning govern fast-memory writes, and how do targeted interventions isolate fast bindings from slow operators?
\textbf{RQ2}~(Section~\ref{sec:study2}): Trained solely on single-step supervision, can HeCo compose three-step natural-language transitions in one output token across unseen phrasings and entity names?
\textbf{RQ3}~(Section~\ref{sec:study3a}): After an unannounced rule switch, which update rules recover reliably and what explains the steady-state accuracy gap relative to online gradients?
\textbf{RQ4}~(Section~\ref{sec:study3b}): In support-free mode, how often does norm-scaled readout alter greedy GSM8K prefixes or WikiText-103 token likelihoods?

\subsection{Experimental Setup, Baselines, and Evaluation Metrics}
\label{sec:setup}

\paragraph{Hardware and Frozen Backbone Verification.}
Primary runs executed on single $80\text{ GiB}$ Google Colab GPUs, while multi-GPU MoE runs (including the native prompt search) used two $40\text{ GiB}$ GPUs on Vertex AI. Both Gemma~4 backbones (\texttt{gemma-4-E2B-it}, $4.63\text{B}$ parameters, and \texttt{gemma-4-26B-A4B-it}, $25.23\text{B}$ parameters) remained strictly frozen in BF16, whereas the external interface and slow buffers ran in FP32 (single-GPU MoE peak memory: $50.96\text{ GiB}$). Across $580{,}320$ token-level routing decisions, MoE attained an entropy-based effective expert count of $121.92/128$ ($95.25\%$), with centered feature ranks of $7$, $7$, and $3$ for keys, values, and operators. Table~\ref{tab:datasets} summarizes all dataset splits; the $512$ blind new-phrasing episodes per backbone were generated only after freezing the evaluation code and all $12$ confirmation checkpoints.

\paragraph{Comparative Baselines.}
Writing $C_{sf}$ for factorial edge configurations with slow memory $s\in\{0,1\}$ and fast memory $f\in\{0,1\}$ (so full HeCo is \texttt{C11}), we evaluate four baseline families:
(1)~\emph{Edge ablations and causal interventions}: isolated interface \texttt{R0} ($\mathbf{W}=\mathbf{S}=\mathbf{F}=\mathbf{0}$), base-only \texttt{C00}, slow-only \texttt{C10}, fast-only \texttt{C01}, donor fast memory (\texttt{F\_donor}), zeroed or entry-shuffled slow banks (\texttt{S\_zero}, \texttt{S\_shuffle}), linearly folded weights (\texttt{S\_fold}), and matched vs.\ mismatched zero-optimizer operator rebuild (\texttt{S\_rebuild}).
(2)~\emph{Matched-capacity gradient banks}: in Studies~I and~II, \texttt{G4} trains an identical $4\times 16\times 16$ slow bank via end-to-end task gradients inside the same circuit; in Study~III-A, \texttt{G-bank} freezes the interface and updates only the slow bank with AdamW (learning rate $0.003$) under the same norm cap $c_S=1.0$.
(3)~\emph{Native prompting and retrieval}: for one-token confirmation we searched $11$ prompt/retrieval templates per backbone; for the $160$-token blind transfer test we pre-selected between two candidates on $128$ independent episodes per backbone, choosing the full transition table on Dense (\texttt{NativeTable/p0/k0}) and eight retrieved examples on MoE (\texttt{NativeRetrieve/p2/k8}).
(4)~\emph{Online local update schedules}: single-batch overwrite \texttt{Latest} ($\eta_S=1$), long-window EMA \texttt{H32} ($\eta_S=1/32$), and frozen slow memory \texttt{S\_frozen} ($\eta_S=0$).

\paragraph{Evaluation Metrics.}
Our primary metric across all symbolic and natural-language state-tracking splits is \textbf{unmasked full-vocabulary exact match} over all $262{,}144$ tokens, averaged across the $8$ queries within each episode and then across episodes. Candidate-set accuracy restricts $\arg\max$ to the eight digit tokens; composite score $C$ and spectral-entropy effective rank \citep{roy2007effective} are defined in Appendix~\ref{app:metrics}. Multi-seed evaluations report mean $\pm$ sample SD.

\begin{table}[!t]
\centering
\caption{Summary of experimental benchmarks, data isolation, scale, and primary evaluation metrics.}
\label{tab:datasets}
\footnotesize
\setlength{\tabcolsep}{4.2pt}
\begin{tabularx}{\linewidth}{@{}>{\raggedright\arraybackslash}p{.18\linewidth}>{\raggedright\arraybackslash}p{.27\linewidth}>{\raggedright\arraybackslash}p{.25\linewidth}Y@{}}
\toprule
\textbf{Study \& Question} & \textbf{Data Source \& Conditioning} & \textbf{Scale} & \textbf{Primary Metrics} \\
\midrule
\textbf{Study I (RQ1)}\newline Symbolic 1-Hop & Synthetic $8$-key, $8$-value, $4$-op schema; category centering & $16{,}384$ train, $4{,}096$ rebuild; $1{,}024$ each for dev, held-out, unseen perm., $M{\in}\{4,6\}$ & Full-vocab accuracy, empirical spectral eff.\ rank \citep{roy2007effective}, interventions \& rebuild \\
\addlinespace[2pt]
\textbf{Study II (RQ2)}\newline 3-Hop Transfer & Disjoint-entity NL phrasings; Dense-\texttt{r7}/\texttt{r8} vs.\ MoE-\texttt{r11} conditioning & $16{,}384$ 1-hop train; $1{,}024$ dev; $256$/hop confirm ($6$ seeds); $512$ blind unseen phrasing & Full-vocab accuracy, same-circuit \texttt{G4}/\texttt{C01} comparison, paired gain over native prompts \\
\addlinespace[2pt]
\textbf{Study III-A (RQ3)}\newline Online Shifts & Fixed seed-$17$ ports + neutral $\mathbf{W}_0$; $8$ streams $\times$ $2$ noise tiers & $64$ steady + $112$ shift runs/track ($3{,}538{,}944$ feedbacks/track) & Phase accuracies; streams reaching $95\%$ of independent local \texttt{H32} probe \\
\addlinespace[2pt]
\textbf{Study III-B (RQ4)}\newline Support-Free & Disjoint GSM8K train sample \citep{cobbe2021training}; full eligible WikiText-103 census \citep{merity2017pointer} & $320$ GSM8K ($16$-tok prefix); $45$ WikiText passages ($\le 2{,}000$ tok, $79{,}751$ total); $6$ ckpts/track & Union token change \& harm counts; conditional/coupled bounds; passage-mean $\Delta\mathrm{NLL}$ \\
\bottomrule
\end{tabularx}
\end{table}

\subsection{Study I (RQ1): Factor Disentanglement, Low-Rank Concentration, and Interventions}
\label{sec:study1}

\paragraph{Validating Proposition~\ref{prop:geometry} on Anisotropy Collapse.}
Before category centering and bias-free port/relay calibration, Dense fast-only \texttt{C01} triggered $326{,}983$ fast-memory norm clips across $2{,}048$ training steps and stalled at chance ($11.95\%$ dev accuracy, candidate NLL $2.080$). Introducing category centering, bias-free dual ports, and round-$0$ value relay alignment eliminated clipping entirely ($0$ hits), brought empirical fast-memory norm to $1.0661$ (matching Proposition~\ref{prop:geometry}'s $1.0690$ prediction), and brought \texttt{C01} close to the $25\%$ hidden-operator reference ($25.38\%$ dev accuracy, candidate NLL $1.390 \approx \ln 4$).

\paragraph{Comparative Generalization and Causal Interventions.}
Across held-out test episodes, three-seed replications, $1{,}024$ episodes with permutations held out from training, and \textbf{variable support sizes $\bm{M\in\{4,6,8\}}$} (evaluated directly from $M=8$ checkpoints without retraining), both HeCo (\texttt{C11}) and \texttt{G4} reach \textbf{100.00\%} full-vocabulary accuracy and $100.00\%$ composite score $C$ on Dense and MoE (Table~\ref{tab:study1}; the held-out episode-paired comparison of composite score $C$ for \texttt{C11} vs.\ \texttt{C01} gives $p_{\mathrm{Holm}}\le 0.005$ after correction for $10$ tests \citep{holm1979simple}, whereas $n=3$ seeds alone cannot power a two-sided seed-level permutation test at $\alpha=0.05$; see Appendix Table~\ref{tab:app_v1_full}). For seeds $17,29,43$, the rounded spectral-entropy effective ranks of HeCo's stacked operators are $7,7,6$ on Dense and $7,6,7$ on MoE. The gradient-trained \texttt{G4} bank has rank $11$ in all six runs by the same measure. Without fast memory, \texttt{R0}/\texttt{C00}/\texttt{C10} remain at $1/8$ candidate chance, with $\|\mathbf{S}_{BC}\|_F \le 1.1\times 10^{-3}$ in \texttt{C10} confirming that slow updates stay quiescent when episodic bindings are absent. Read-only causal interventions further separate the two edges: transplanting another episode's fast memory (\texttt{F\_donor}) reduces accuracy to $12.32\%$, zeroing or shuffling $\mathbf{S}_{BC}$ drops accuracy to $9.59\%$--$22.08\%$, folding $\mathbf{W}_{BC}+\mathbf{S}_{BC}[j]$ into one fixed matrix per operator (\texttt{S\_fold}) preserves $100.00\%$ accuracy up to FP64 machine precision ($\le 2.58\times 10^{-14}$ max logit difference), and accumulating $4{,}096$ forward-only episodes from $\mathbf{S}_{BC}=\mathbf{0}$ (\texttt{S\_rebuild}, $0$ optimizer steps) restores $100.00\%$ under matched feedback vs.\ $25.63\%$ / $15.58\%$ under mismatched feedback.

\begin{table}[!t]
\centering
\caption{Study~I (RQ1) symbolic single-hop comparison ($1{,}024$ episodes per split; unmasked full-vocabulary exact match).}
\label{tab:study1}
\scriptsize
\setlength{\tabcolsep}{3.5pt}
\begin{tabularx}{\linewidth}{@{}lccccY@{}}
\toprule
\textbf{Method / Intervention} & \textbf{Dense Held-Out} & \textbf{MoE Held-Out} & \textbf{Eff.\ Rank} & \textbf{Unseen Perm.$^\dagger$} & \textbf{Plasticity / Transfer Role} \\
\midrule
\texttt{R0/C00/C10} (no fast mem.) & 12.40/12.40/12.38\% & 0.00$^*$/12.33/12.38\% & --- & 0.00--13.02\%$^*$ & No episodic binding ($\|\mathbf{S}_{BC}\|_F{\approx}0$) \\
\texttt{C01} (fast only, calibrated) & 24.67\% & 24.76\% & 0,0,0 & 24.87 / 24.45\% & Fast $\mathbf{F}_{AB}$ only ($M{\in}\{4,6\}$: $24.3$--$25.3\%$) \\
\textbf{HeCo (\texttt{C11}, local cov.)} & \textbf{100.00\%} & \textbf{100.00\%} & \textbf{7,7,6 / 7,6,7} & \textbf{100.00\%} & Fast + Slow ($M{\in}\{4,6\}$: \textbf{100.00\%}) \\
\textbf{\texttt{G4} (gradient bank)} & \textbf{100.00\%} & \textbf{100.00\%} & 11,11,11 & \textbf{100.00\%} & Gradient slow bank ($M{\in}\{4,6\}$: \textbf{100.00\%}) \\
\midrule
\texttt{F\_donor} / \texttt{S\_zero} / \texttt{S\_shuffle} & 12.32 / 22.08 / 19.31\% & 12.32 / 12.37 / 9.59\% & --- & --- & Causal necessity of $\mathbf{F}_{AB}$ \& $\mathbf{S}_{BC}$ \\
\texttt{S\_fold} (linear merge) & \textbf{100.00\%} & \textbf{100.00\%} & --- & --- & Fixed bank $\mathbf{W}_{BC}+\mathbf{S}_{BC}[j]$ ($\le 2.58{\times}10^{-14}$) \\
\texttt{S\_rebuild} (match / mismatch) & \textbf{100.00\%} / 25.63\% & \textbf{100.00\%} / 15.58\% & --- & \textbf{100.00\%} & $0$-optimizer rebuild from $\mathbf{S}_{BC}=\mathbf{0}$ \\
\bottomrule
\end{tabularx}
\par\smallskip\raggedright\scriptsize $^*$ MoE \texttt{R0} scores $0.00\%$ full-vocab ($12.40\%$ / $12.19\%$ candidate) without inter-region readout; other no-fast controls score $12.19\%$--$13.02\%$. $^\dagger$ Dual values list Dense / MoE; \texttt{S\_rebuild} reports matched rebuild. Effective rank lists seeds $17,29,43$.
\end{table}

\subsection{Study II (RQ2): Single-Hop Supervision to Three-Hop Natural-Language Composition}
\label{sec:study2}

All learned models in Study~II train strictly on \textbf{single-hop} supervision ($16{,}384$ episodes) and execute three-hop queries along explicit operator chains via soft-value re-anchoring (dev hop~$1\in\{\mathrm{op}_0,\mathrm{op}_1\}$; confirmation and blind unseen-phrasing hop~$1\in\{\mathrm{op}_2,\mathrm{op}_3\}$; hops~$2,3\in\mathcal{O}$; exact hidden-chain Bayes ceiling $21.875\%$). The finalized pipelines are \textbf{Dense-\texttt{r8}} and \textbf{MoE-\texttt{r11}}; the three-seed Dense development comparison used \texttt{r7}, which is identical to \texttt{r8} whenever a support set is present (\texttt{r8} adds norm-scaled support-free readout).

\paragraph{Training and Fixed-Checkpoint Geometry Comparisons.}
Two controlled comparisons separate representation conditioning from model capacity---the first varying a training regularizer on Dense, and the second intervening on features fed into a fixed MoE checkpoint:
(1)~Between seed-$17$ Dense runs \texttt{r6} and \texttt{r7}, replacing zero-mean simplex Gram regularization with orthonormal $\mathbf{I}_8$ regularization reduced final-hop non-digit emissions from $34.83\%$ to $6.49\%$ and lifted full-vocabulary \texttt{dev3} accuracy from \textbf{50.60\% (candidate 75.43\%) to 61.41\%}.
(2)~On the earlier chat-templated MoE checkpoint (\texttt{r10}, seed~$17$), wrapping short fields in assistant turn markers reduced same-digit value cosine between training and unlabeled confirmation templates to $+0.017$, while mean off-diagonal $|\cos|$ across projected entity keys rose from $0.143$ on training entities to $0.355$ on development entities. Holding checkpoint weights and all $1{,}024$ three-hop development episodes fixed, substituting training-phrasing operator and value vectors lifted full-vocabulary accuracy from \textbf{$16.66\%$ to $81.19\%$}, and additionally substituting slot-aligned training entity-key vectors reached \textbf{$100.00\%$}. Training from scratch with plain-text Polar/ZCA whitening, $\mathcal{L}_{\mathrm{tpl}}$, and $\mathcal{L}_{\mathrm{iso}}$ (\textbf{MoE-\texttt{r11}}) then averaged $95.83\%\pm 5.79\%$ across three development seeds and $94.15\%\pm 5.11\%$ across six frozen checkpoints on the post-freeze test.

\begin{figure}[!t]
\centering
\resizebox{0.96\linewidth}{!}{%
\begin{tikzpicture}[font=\footnotesize, >=Latex]
  \draw[draw=cbGray!35, rounded corners=2pt, fill=cbGray!4] (10.30, 3.62) rectangle (16.60, 4.14);
  \filldraw[fill=cbBlue, draw=cbBlue!80!black, very thin] (10.50, 3.79) rectangle ++(0.26, 0.18);
  \node[anchor=west, font=\scriptsize\bfseries] at (10.84, 3.88) {MoE ($25.23\text{B}$)};
  \filldraw[fill=cbGreen, draw=cbGreen!80!black, very thin] (13.68, 3.79) rectangle ++(0.26, 0.18);
  \node[anchor=west, font=\scriptsize\bfseries] at (14.02, 3.88) {Dense ($4.63\text{B}$)};

  \foreach \pct/\xpos in {0/5.10, 20/6.94, 40/8.78, 60/10.62, 80/12.46, 100/14.30} {
    \draw[cbGray!20, thin] (\xpos, 0.40) -- (\xpos, 3.48);
    \draw[cbGray, semithick] (\xpos, 0.40) -- (\xpos, 0.28) node[below=2pt, font=\scriptsize] {\pct\%};
  }
  \draw[->, thick, cbGray] (5.10, 0.40) -- (14.85, 0.40);
  \draw[thick, cbGray] (5.10, 0.40) -- (5.10, 3.48);
  \node[font=\footnotesize, text=cbGray] at (9.85, -0.46) {Natural-Language 3-Hop Unmasked Full-Vocabulary Accuracy (\%, Trained Solely on 1-Hop Feedback)};

  \draw[cbOrange!90!black, dashed, thick] (7.11, 0.40) -- (7.11, 3.60);
  \node[anchor=south, font=\scriptsize\bfseries, text=cbOrange!90!black] at (7.11, 3.64) {Hidden-Chain Bayes Ceiling (21.88\%)};

  \node[anchor=east, font=\scriptsize\bfseries, align=right] at (4.92, 3.06) {Blind Unseen-Phrasing HeCo\\[-1pt]{\normalfont\scriptsize ($512$ post-freeze episodes, $6$ ckpts)}};
  \filldraw[fill=cbBlue, draw=cbBlue!85!black, very thin] (5.10, 3.09) rectangle (13.76, 3.32);
  \draw[cbGray!90!black, semithick] (13.29, 3.205) -- (14.23, 3.205);
  \draw[cbGray!90!black, semithick] (13.29, 3.155) -- (13.29, 3.255) (14.23, 3.155) -- (14.23, 3.255);
  \node[anchor=west, font=\scriptsize\bfseries, text=cbBlue] at (14.32, 3.205) {$94.15\% \pm 5.11\%$};
  \filldraw[fill=cbGreen, draw=cbGreen!85!black, very thin] (5.10, 2.80) rectangle (9.12, 3.03);
  \draw[cbGray!90!black, semithick] (8.26, 2.915) -- (9.99, 2.915);
  \draw[cbGray!90!black, semithick] (8.26, 2.865) -- (8.26, 2.965) (9.99, 2.865) -- (9.99, 2.965);
  \node[anchor=west, font=\scriptsize\bfseries, text=cbGreen!90!black] at (10.08, 2.915) {$43.73\% \pm 9.39\%$};

  \draw[cbGray!55, densely dotted, semithick] (0.55, 2.64) -- (16.55, 2.64);

  \node[anchor=east, font=\scriptsize\bfseries, align=right] at (4.92, 2.24) {Same-Circuit HeCo (\texttt{C11})\\[-1pt]{\normalfont\scriptsize (Local EMA $\mathbf{S}_{BC}$, $3$-seed pilot)}};
  \filldraw[fill=cbBlue, draw=cbBlue!85!black, very thin] (5.10, 2.27) rectangle (13.92, 2.50);
  \draw[cbGray!90!black, semithick] (13.38, 2.385) -- (14.30, 2.385);
  \draw[cbGray!90!black, semithick] (13.38, 2.335) -- (13.38, 2.435) (14.30, 2.335) -- (14.30, 2.435);
  \node[anchor=west, font=\scriptsize\bfseries, text=cbBlue] at (14.39, 2.385) {$95.83\% \pm 5.79\%$};
  \filldraw[fill=cbGreen, draw=cbGreen!85!black, very thin] (5.10, 1.98) rectangle (10.90, 2.21);
  \draw[cbGray!90!black, semithick] (10.61, 2.095) -- (11.18, 2.095);
  \draw[cbGray!90!black, semithick] (10.61, 2.045) -- (10.61, 2.145) (11.18, 2.045) -- (11.18, 2.145);
  \node[anchor=west, font=\scriptsize\bfseries, text=cbGreen!90!black] at (11.27, 2.095) {$63.00\% \pm 3.10\%$};

  \node[anchor=east, font=\scriptsize, align=right] at (4.92, 1.46) {Same-Circuit \texttt{G4} (Gradient)\\[-1pt]{\scriptsize (AdamW slow bank, $3$-seed pilot)}};
  \filldraw[fill=cbBlue!55, draw=cbBlue, very thin] (5.10, 1.49) rectangle (14.00, 1.72);
  \draw[cbGray!90!black, semithick] (13.72, 1.605) -- (14.29, 1.605);
  \draw[cbGray!90!black, semithick] (13.72, 1.555) -- (13.72, 1.655) (14.29, 1.555) -- (14.29, 1.655);
  \node[anchor=west, font=\scriptsize, text=cbBlue!85!black] at (14.39, 1.605) {$96.79\% \pm 3.11\%$};
  \filldraw[fill=cbGreen!55, draw=cbGreen, very thin] (5.10, 1.20) rectangle (10.57, 1.43);
  \draw[cbGray!90!black, semithick] (9.50, 1.315) -- (11.65, 1.315);
  \draw[cbGray!90!black, semithick] (9.50, 1.265) -- (9.50, 1.365) (11.65, 1.265) -- (11.65, 1.365);
  \node[anchor=west, font=\scriptsize, text=cbGreen!85!black] at (11.74, 1.315) {$59.50\% \pm 11.65\%$};

  \node[anchor=east, font=\scriptsize, align=right] at (4.92, 0.70) {Fast-Only \texttt{C01} ($\mathbf{S}_{BC}{=}\mathbf{0}$)\\[-1pt]{\scriptsize (Same interface \& loop, seed $17$)}};
  \filldraw[fill=cbBlue!28, draw=cbBlue, very thin] (5.10, 0.73) rectangle (6.87, 0.96);
  \node[anchor=west, font=\scriptsize, text=cbBlue!85!black] at (7.22, 0.845) {$19.23\%$};
  \filldraw[fill=cbGreen!28, draw=cbGreen, very thin] (5.10, 0.44) rectangle (6.56, 0.67);
  \node[anchor=west, font=\scriptsize, text=cbGreen!85!black] at (7.22, 0.555) {$15.83\%$};
\end{tikzpicture}%
}
\caption{Three-hop exact-match accuracy after single-step supervision. On development episodes, the local bank has the higher three-seed mean on Dense while the gradient bank has the higher mean on MoE; the top pair shows HeCo on $512$ blind new-phrasing episodes evaluated after checkpoint freeze. Error bars denote $\pm 1$ sample SD across $3$ pilot seeds or $6$ confirmation checkpoints (capped at $100\%$); fast-only \texttt{C01} uses seed~$17$.}
\label{fig:transfer}
\end{figure}
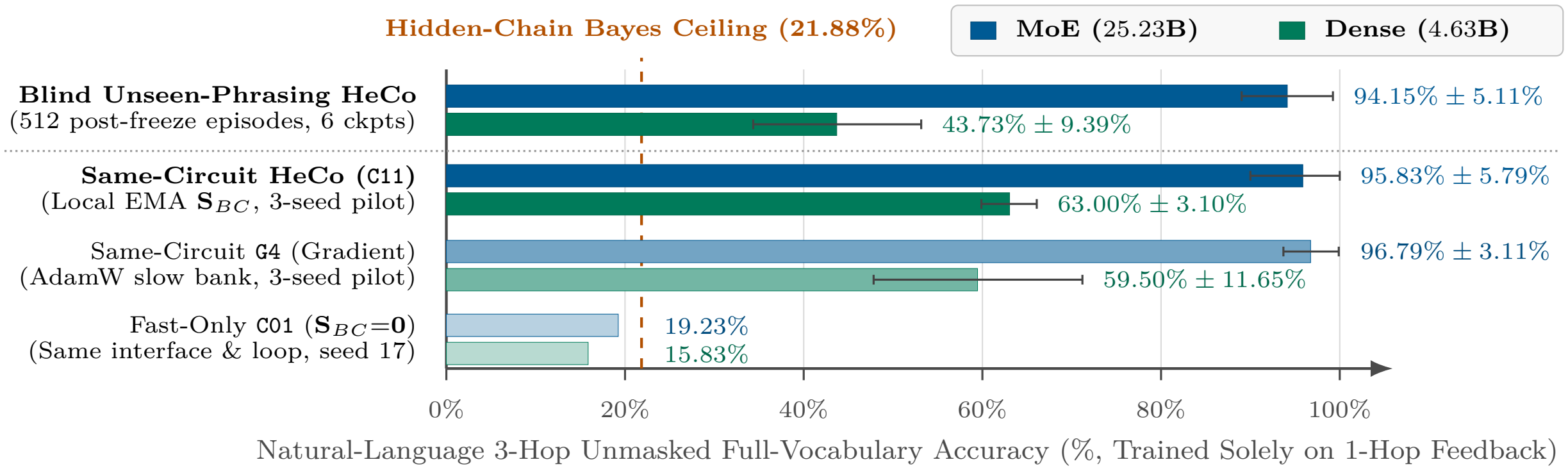

\paragraph{Three-Tier Comparative Evaluation.}
Figure~\ref{fig:transfer} and Table~\ref{tab:study2} separate the same-circuit comparison against gradient banks from two held-out evaluations against native prompting:
\begin{enumerate}
  \item \textbf{Tier~1 --- Same-circuit development comparison ($1{,}024$ episodes):} With fast memory alone (\texttt{C01}, seed~$17$), three-hop accuracy stays below the $21.88\%$ hidden-chain Bayes reference ($15.83\%$ Dense, $19.23\%$ MoE). Across three seeds, HeCo and gradient-trained \texttt{G4} average $\bm{63.00\%\pm 3.10\%}$ vs.\ $59.50\%\pm 11.65\%$ on Dense, and $\bm{95.83\%\pm 5.79\%}$ vs.\ $96.79\%\pm 3.11\%$ on MoE (MoE candidate-set means: $99.19\%$ and $98.89\%$). Zeroing either memory or cyclically shifting the slow banks drops full-vocabulary accuracy to $0.00\%$--$15.10\%$, while a symbolic executor built from observed training transitions solves $100\%$ of all $8{,}192$ development queries per track.
  \item \textbf{Tier~2 --- Six-seed held-out confirmation ($256$ episodes/hop):} Across six fresh seeds ($101$--$127$), loop-free single-hop confirmation (\texttt{confirm1}) reaches $\bm{71.85\% \pm 8.42\%}$ vs.\ $24.02\%$ on Dense-\texttt{r8} ($\bm{+47.83}$\textbf{~pp}, $95\%$ crossed CI $[+41.61,+54.43]$, and $+23.36$~pp above the post-hoc best prompt at $48.49\%$) and $\bm{99.98\% \pm 0.04\%}$ vs.\ $99.61\%$ on MoE-\texttt{r11}. On three-hop \texttt{confirm3}, HeCo reaches $\bm{52.56\% \pm 9.60\%}$ on Dense-\texttt{r8} and $\bm{98.17\% \pm 3.39\%}$ on MoE-\texttt{r11}, exceeding pre-selected $1$-token prompts by $\bm{+51.68}$\textbf{~pp} ($[+45.29,+59.55]$) and $\bm{+97.00}$\textbf{~pp} ($[+94.15,+98.97]$; $6/6$ positive seeds per track, $p=0.03125$ per pre-specified within-track sign-flip test, or $p_{\mathrm{Holm}}=0.0625$ across both tracks) and exceeding post-hoc best $1$-token prompts ($10.16\%$ / $4.98\%$) by $+42.41$ and $+93.19$~pp. Prompt-search diagnostics clarify why one-token prompting degrades from one hop to three hops: among $11$ candidate templates, seven fit within the $8{,}192$-token window while four overflow; although every $(o,v)$ pair appears at least $3{,}983$ times across the $131{,}072$ training transitions ($100\%$ \texttt{NativeTable} coverage), retrieving examples by initial state covers the hop-$2$ transition $(o_2,v_1)$ in \textbf{0/256} cases whenever hop~$1$ alters the state, consistent with MoE \texttt{NativeRetrieve} dropping from $99.61\%$ on \texttt{confirm1} to $1.17\%$ on \texttt{confirm3}. Because MoE-\texttt{r11}'s development probe inspected unlabeled Tier-2 templates and $32$ separate seed-$101$ anchors (with zero confirmation labels used and confirmation scored on independent seed $926005$), Tier~3 was constructed strictly after freezing all $12$ checkpoints and evaluation code.
  \item \textbf{Tier~3 --- Blind post-freeze unseen-phrasing \& new-entity transfer ($512$ episodes $= 4{,}096$ queries, $0$ optimizer steps):} Tested on a held-out initial-state phrasing and four disjoint $8$-entity pools, single-token HeCo readout achieves $\bm{43.73\% \pm 9.39\%}$ on Dense-\texttt{r8} (checkpoint range $29.08\%$--$55.71\%$, pool means $40.95\%$--$46.78\%$) and $\bm{94.15\% \pm 5.11\%}$ on MoE-\texttt{r11} (range $85.01\%$--$98.10\%$, pool means $93.38\%$--$94.81\%$), with all $12/12$ checkpoints above the $21.875\%$ hidden-chain reference. Under a $160$-token output budget (inputs $\le 1{,}373 \ll 8{,}192$ tokens; prompts pre-selected on $128$ independent episodes where MoE scored $0/1{,}024$ on both \texttt{NativeTable} and \texttt{NativeRetrieve/p2/k8}), native prompts supplied with training transition examples hit the $160$-token cap on $98.95\%$ and $100.00\%$ of queries, scoring $0.27\%$ and $0.00\%$. Intersecting episode-level Hoeffding and empirical Bernstein bounds \citep{hoeffding1963probability,maurer2009empirical} gives simultaneous $97.5\%$ CIs of $[+36.12,+50.81]$ and $[+87.76,+100.00]$~pp around the paired gains of $+43.47$ and $+94.15$~pp.
\end{enumerate}

\begin{table}[!t]
\centering
\caption{Study~II (RQ2) natural-language comparative results across dev controls (A), 6-seed confirmation (B), and blind post-freeze unseen-phrasing transfer (C). Dense uses \texttt{r7} in A and \texttt{r8} in B and C.}
\label{tab:study2}
\scriptsize
\setlength{\tabcolsep}{4pt}
\begin{tabularx}{\linewidth}{@{}l>{\centering\arraybackslash}p{.24\linewidth}>{\centering\arraybackslash}p{.25\linewidth}Y@{}}
\toprule
\textbf{Evaluation Tier \& Method} & \textbf{Dense ($4.63\text{B}$)} & \textbf{MoE ($25.23\text{B}$)} & \textbf{Comparison Notes} \\
\midrule
\multicolumn{4}{@{}l}{\textbf{A. Same-Circuit Dev Controls ($1{,}024$ episodes $= 8{,}192$ queries; $n=3$ pilot seeds)}} \\
Fast-only \texttt{C01} (1-hop / 3-hop) & 24.89\% / 15.83\% & 30.76\% / 19.23\% & Seed $17$; $\mathbf{S}_{BC}=\mathbf{0}$ \\
Gradient bank \texttt{G4} (1-hop / 3-hop) & \textbf{75.64$\pm$3.85\%} / 59.50$\pm$11.65\% & \textbf{100.00$\pm$0.00\%} / \textbf{96.79$\pm$3.11\%} & AdamW slow bank (3 seeds) \\
\textbf{HeCo (\texttt{C11}, 1-hop / 3-hop)} & 74.28$\pm$4.19\% / \textbf{63.00$\pm$3.10\%} & \textbf{100.00$\pm$0.00\%} / 95.83$\pm$5.79\% & Zero-backprop covariance EMA \\
HeCo 3-hop causal interventions & 12.69 / 11.34 / 5.83\% & 11.89 / 15.10 / 0.00\% & \texttt{F\_zero} / \texttt{S\_zero} / \texttt{S\_shuffle} \\
\midrule
\multicolumn{4}{@{}l}{\textbf{B. Held-Out Confirmation ($6$ fresh seeds $101$--$127$, $256$ episodes/hop)}} \\
\textbf{HeCo loop-free 1-hop} (vs.\ pre-sel.) & \textbf{71.85$\pm$8.42\%} (24.02\%) & \textbf{99.98$\pm$0.04\%} (99.61\%) & Zero loop ($+47.83$ / $+0.37$~pp) \\
\textbf{HeCo 3-hop full-vocab} (candidate) & \textbf{52.56$\pm$9.60\%} (57.04\%) & \textbf{98.17$\pm$3.39\%} (99.58\%) & $6/6$ seeds win ($p{=}0.03125$/track) \\
Pre-selected / post-hoc best 1-tok prompt & 0.88\% / 10.16\% & 1.17\% / 4.98\% & \texttt{NativeRetrieve} $0/256$ hop-$2$ cov. \\
\midrule
\multicolumn{4}{@{}l}{\textbf{C. Blind Post-Freeze Unseen-Phrasing \& New-Entity Test ($512$ episodes $= 4{,}096$ queries)}} \\
\textbf{HeCo final 1-token readout} & \textbf{43.73$\pm$9.39\%} & \textbf{94.15$\pm$5.11\%} & $0$ opt.\ steps; $12/12$ ckpts $>21.88\%$ \\
Native prompt ($160$-tok output budget) & 0.27\% (98.95\% capped) & 0.00\% (100.00\% capped) & Inputs $\le 1{,}373$; MoE dev \texttt{NativeTable} $0/1{,}024$ \\
\bottomrule
\end{tabularx}
\end{table}

\subsection{Study III-A (RQ3): Non-Stationary Online Rule Replacement and Steady-State Diagnostics}
\label{sec:study3a}

Locking the seed-$17$ interface, resetting $\mathbf{S}_{BC}=\mathbf{0}$, and substituting a neutral rank-$1$ base edge $\mathbf{W}_0$, we evaluated $8$ streams across $2$ write-noise tiers ($\alpha_{\mathrm{noise}}\in\{0,0.5\}$, measured noise-to-signal energy ratio $0.250$ at $\alpha_{\mathrm{noise}}=0.5$) on each backbone. Across $64$ steady-state runs ($128$ steps) and $112$ shift runs ($A_1\to B\to A_2$, $192$ steps), each track processed $3{,}538{,}944$ query feedbacks scored strictly pre-update. Following the unannounced switch from $A_1$ to non-commutative rule set $B$, recovery required three consecutive probes ($4$ updates apart) reaching at least $95\%$ of that condition's independent step-$128$ \texttt{H32} reference plateau ($21.62\%$--$22.34\%$ on Dense; $32.98\%$--$35.21\%$ on MoE).

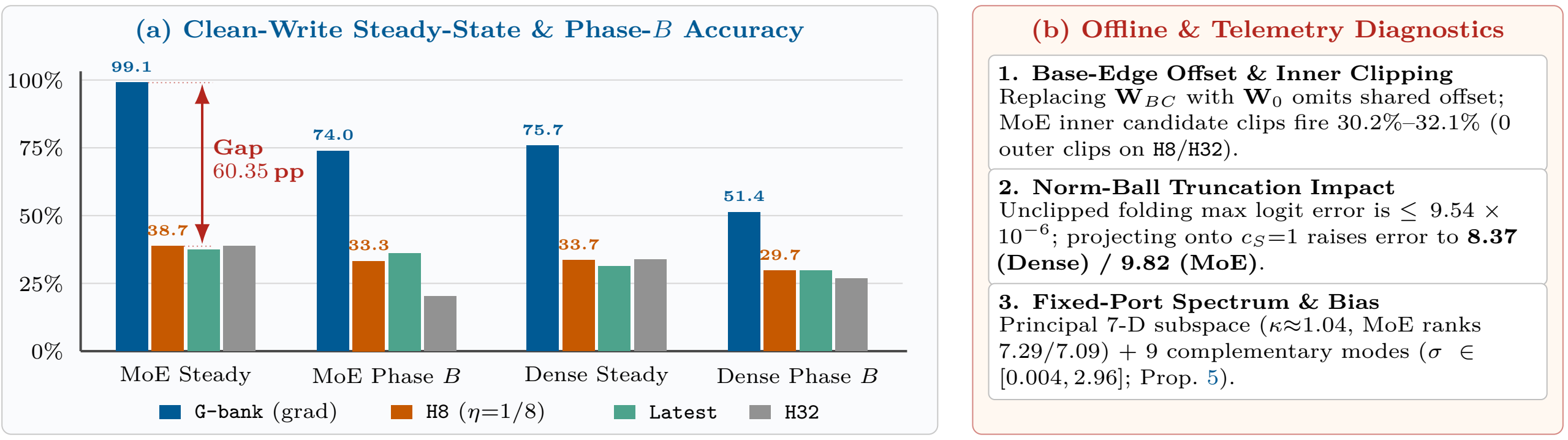
\begin{figure}[!t]
\centering
\resizebox{\linewidth}{!}{%
\begin{tikzpicture}[font=\footnotesize, >=Latex]
  \begin{scope}[shift={(0,0)}]
    \draw[draw=cbGray!30, rounded corners=3pt, fill=cbLightBg!45] (-0.85, -0.75) rectangle (9.85, 4.15);
    \node[font=\footnotesize\bfseries, text=cbBlue] at (4.50, 3.86) {(a) Clean-Write Steady-State \& Phase-$B$ Accuracy};

    \foreach \pct/\yy in {0/0.20, 25/0.975, 50/1.75, 75/2.525, 100/3.30} {
      \draw[cbGray!22, thin] (0.05, \yy) -- (9.45, \yy);
      \node[anchor=east, font=\scriptsize] at (-0.02, \yy) {\pct\%};
    }
    \draw[thick, cbGray] (0.05, 0.20) -- (9.50, 0.20);
    \draw[thick, cbGray] (0.05, 0.20) -- (0.05, 3.40);

    \fill[cbBlue]   (0.45, 0.20) rectangle (0.82, 3.27); \node[above=0pt, font=\tiny\bfseries, text=cbBlue] at (0.635, 3.27) {99.1};
    \fill[cbOrange] (0.86, 0.20) rectangle (1.23, 1.40); \node[above=0pt, font=\tiny\bfseries, text=cbOrange] at (1.045, 1.40) {38.7};
    \fill[cbGreen!70] (1.27, 0.20) rectangle (1.64, 1.36);
    \fill[cbGray!60]  (1.68, 0.20) rectangle (2.05, 1.40);
    \node[font=\scriptsize] at (1.25, -0.08) {MoE Steady};

    % Fixed bar-label height: y = 1.23 (directly atop 33.3% orange bar, below 36.2% Latest bar at 1.32)
    \fill[cbBlue]   (2.75, 0.20) rectangle (3.12, 2.49); \node[above=0pt, font=\tiny\bfseries, text=cbBlue] at (2.935, 2.49) {74.0};
    \fill[cbOrange] (3.16, 0.20) rectangle (3.53, 1.23); \node[above=0pt, font=\tiny\bfseries, text=cbOrange] at (3.345, 1.23) {33.3};
    \fill[cbGreen!70] (3.57, 0.20) rectangle (3.94, 1.32);
    \fill[cbGray!60]  (3.98, 0.20) rectangle (4.35, 0.83);
    \node[font=\scriptsize] at (3.55, -0.08) {MoE Phase $B$};

    \fill[cbBlue]   (5.15, 0.20) rectangle (5.52, 2.55); \node[above=0pt, font=\tiny\bfseries, text=cbBlue] at (5.335, 2.55) {75.7};
    \fill[cbOrange] (5.56, 0.20) rectangle (5.93, 1.24); \node[above=0pt, font=\tiny\bfseries, text=cbOrange] at (5.745, 1.24) {33.7};
    \fill[cbGreen!70] (5.97, 0.20) rectangle (6.34, 1.17);
    \fill[cbGray!60]  (6.38, 0.20) rectangle (6.75, 1.25);
    \node[font=\scriptsize] at (5.95, -0.08) {Dense Steady};

    \fill[cbBlue]   (7.45, 0.20) rectangle (7.82, 1.79); \node[above=0pt, font=\tiny\bfseries, text=cbBlue] at (7.635, 1.79) {51.4};
    \fill[cbOrange] (7.86, 0.20) rectangle (8.23, 1.12); \node[above=0pt, font=\tiny\bfseries, text=cbOrange] at (8.045, 1.12) {29.7};
    \fill[cbGreen!70] (8.27, 0.20) rectangle (8.64, 1.12);
    \fill[cbGray!60]  (8.68, 0.20) rectangle (9.05, 1.03);
    \node[font=\scriptsize] at (8.25, -0.08) {Dense Phase $B$};

    \fill[cbBlue] (0.95, -0.58) rectangle ++(0.24, 0.16); \node[anchor=west, font=\scriptsize] at (1.23, -0.50) {\texttt{G-bank} (grad)};
    \fill[cbOrange] (3.60, -0.58) rectangle ++(0.24, 0.16); \node[anchor=west, font=\scriptsize] at (3.88, -0.50) {\texttt{H8} ($\eta{=}1/8$)};
    \fill[cbGreen!70] (6.15, -0.58) rectangle ++(0.24, 0.16); \node[anchor=west, font=\scriptsize] at (6.43, -0.50) {\texttt{Latest}};
    \fill[cbGray!60] (7.70, -0.58) rectangle ++(0.24, 0.16); \node[anchor=west, font=\scriptsize] at (7.98, -0.50) {\texttt{H32}};

    \draw[cbRed!60, densely dotted] (0.82, 3.27) -- (1.56, 3.27);
    \draw[cbRed!60, densely dotted] (1.23, 1.40) -- (1.56, 1.40);
    \draw[<->, cbRed, thick] (1.44, 1.42) -- (1.44, 3.26);
    \node[anchor=west, font=\scriptsize\bfseries, text=cbRed, align=left, inner sep=1.5pt] at (1.50, 2.38) {Gap\\[-1pt]$60.35$\,pp};
  \end{scope}

  \begin{scope}[shift={(10.25,0)}]
    \draw[draw=cbRed!55, rounded corners=3pt, fill=cbWarnBg] (0.0, -0.75) rectangle (6.75, 4.15);
    \node[font=\footnotesize\bfseries, text=cbRed] at (3.375, 3.86) {(b) Offline \& Telemetry Diagnostics};

    \node[draw=cbGray!35, fill=white, rounded corners=2pt, text width=6.15cm, align=left, font=\scriptsize] at (3.375, 2.92) {\textbf{1. Base-Edge Offset \& Inner Clipping}\\[-1pt]Replacing $\mathbf{W}_{BC}$ with $\mathbf{W}_0$ omits shared offset; MoE inner candidate clips fire $30.2\%$--$32.1\%$ ($0$ outer clips on \texttt{H8}/\texttt{H32}).};

    \node[draw=cbGray!35, fill=white, rounded corners=2pt, text width=6.15cm, align=left, font=\scriptsize] at (3.375, 1.62) {\textbf{2. Norm-Ball Truncation Impact}\\[-1pt]Unclipped folding max logit error is $\le 9.54\times 10^{-6}$; projecting onto $c_S{=}1$ raises error to \textbf{8.37 (Dense) / 9.82 (MoE)}.};

    \node[draw=cbGray!35, fill=white, rounded corners=2pt, text width=6.15cm, align=left, font=\scriptsize] at (3.375, 0.31) {\textbf{3. Fixed-Port Spectrum \& Bias}\\[-1pt]Principal $7$-D subspace ($\kappa{\approx}1.04$, MoE ranks $7.29/7.09$) + $9$ complementary modes ($\sigma\in[0.004,2.96]$; Prop.~\ref{prop:delta_contraction}).};
  \end{scope}
\end{tikzpicture}%
}
\caption{Accuracy under a rule switch and diagnostics with a neutral base edge. The gradient bank has higher cumulative accuracy in every stream. In the offline folding test, projecting a solution onto the permitted norm ball changes the logits, even though the running \texttt{H8} state never hits the outer cap on MoE.}
\label{fig:online}
\end{figure}

\paragraph{Comparative Recovery and Steady-State Telemetry.}
Table~\ref{tab:study3_dyn} summarizes post-shift recovery and phase accuracies. Frozen slow memory (\texttt{S\_frozen}) collapses in Phase~$B$ ($10.12\%$--$10.15\%$ Dense, $2.81\%$--$3.05\%$ MoE; $0/16$ recovery), slow EMA \texttt{H32} adapts too gradually ($7/16$ Dense, $2/16$ MoE), and single-batch overwrite \texttt{Latest} ($\eta_S=1$) fails sustained recovery on $4/16$ Dense and $1/16$ MoE streams despite a slightly higher MoE cumulative shift mean ($36.59\%$ vs.\ $35.48\%$). \textbf{\texttt{H8} ($\eta_S=1/8$) is the only local optimizer-free rule recovering all 16/16 Dense and 16/16 MoE streams (32/32 total)}, outperforming \texttt{Latest} on steady-state and return-$A_2$ accuracy in all four backbone--noise combinations and maintaining the strict per-stream ordering $\texttt{G-bank}>\texttt{H8}>\texttt{Latest}>\texttt{H32}>\texttt{S\_frozen}$ across all $16/16$ Dense shift streams. At the same time, online gradient \texttt{G-bank} achieves higher steady-state accuracy ($67.48\%$--$99.05\%$ vs.\ $31.84\%$--$38.70\%$ for \texttt{H8}). Figure~\ref{fig:online} reports three diagnostics relevant to this gap. (i)~MoE outer \texttt{state\_cap} fired \textbf{0 times} on \texttt{H8}/\texttt{H32} (confirming Proposition~\ref{prop:ema}) vs.\ $110$/$160$ on \texttt{Latest} and $7{,}156$ on \texttt{G-bank}, whereas inner candidate clipping fired on $30.21\%$--$32.10\%$ of updates; (ii)~unclipped offline folding $\mathbf{S}_{\mathrm{req}}[j]=\mathbf{S}_{BC}[j]+\mathbf{W}_{BC}-\mathbf{W}_0$ reproduces the static checkpoint within $\le 9.54\times 10^{-6}$ max logit error, whereas projecting onto $c_S=1.0$ raises max logit error to $8.37$ (Dense) and $9.82$ (MoE); and (iii)~fixed ports retain complementary singular modes ($0.004$--$2.96$ Dense; MoE effective ranks $7.29/7.09$) together with the centered outer-product bias $\mathbf{B}_{\mathrm{Heb}}$ characterized in Proposition~\ref{prop:delta_contraction}.

\begin{table}[!t]
\centering
\caption{Study~III-A (RQ3) steady-stream and non-stationary shift-stream ($A_1\to B\to A_2$) comparison ($8$ streams/tier).}
\label{tab:study3_dyn}
\scriptsize
\renewcommand{\arraystretch}{0.93}
\setlength{\tabcolsep}{3.6pt}
\begin{tabularx}{\linewidth}{@{}Y l c c c c c@{}}
\toprule
\textbf{Backbone \& Noise (95\% thr.)} & \textbf{Update Rule} & \textbf{Steady (L16)} & \textbf{Shift Overall} & \textbf{Phase $B$} & \textbf{Return $A_2$ (L16)} & \textbf{Recov.\ (Steps)} \\
\midrule
\textbf{Dense} clean ($\alpha_{\mathrm{noise}}{=}0.0$) & \textbf{\texttt{G-bank}} (grad) & \textbf{75.70\%} & \textbf{58.49$\pm$2.36\%} & \textbf{51.42\%} & \textbf{75.24\%} & \textbf{8/8} (25.0) \\
mean thr.\ $22.34\%$ & \textbf{\texttt{H8}} ($\eta_S{=}1/8$) & 33.66\% & 32.16$\pm$1.19\% & 29.74\% & 34.20\% & \textbf{8/8} (28.5) \\
 & \texttt{Latest} / \texttt{H32} & 31.25 / 33.89\% & 31.16 / 29.72\% & 29.73 / 26.90\% & 32.12 / 33.86\% & 6/8 (22.7) / 3/8 (36.0) \\
\midrule
\textbf{Dense} noisy ($\alpha_{\mathrm{noise}}{=}0.5$) & \textbf{\texttt{G-bank}} (grad) & \textbf{67.48\%} & \textbf{53.79$\pm$2.38\%} & \textbf{47.36\%} & \textbf{67.83\%} & \textbf{8/8} (24.5) \\
mean thr.\ $21.62\%$ & \textbf{\texttt{H8}} ($\eta_S{=}1/8$) & 31.84\% & 30.75$\pm$1.01\% & 28.73\% & 32.56\% & \textbf{8/8} (25.0) \\
 & \texttt{Latest} / \texttt{H32} & 29.25 / 32.05\% & 29.62 / 28.36\% & 28.41 / 25.78\% & 30.10 / 32.06\% & 6/8 (32.0) / 4/8 (43.0) \\
\midrule
\textbf{MoE} clean ($\alpha_{\mathrm{noise}}{=}0.0$) & \textbf{\texttt{G-bank}} (grad) & \textbf{99.05\%} & \textbf{79.67$\pm$0.27\%} & \textbf{73.95\%} & \textbf{99.37\%} & \textbf{8/8} (24.0) \\
mean thr.\ $35.21\%$ & \textbf{\texttt{H8}} ($\eta_S{=}1/8$) & 38.70\% & 35.92$\pm$0.33\% & 33.32\% & 38.37\% & \textbf{8/8} (30.0) \\
 & \texttt{Latest} / \texttt{H32} & 37.52 / 38.59\% & 37.43 / 29.01\% & 36.19 / 20.37\% & 37.15 / 35.86\% & 7/8 (34.9) / 0/8 (---) \\
\midrule
\textbf{MoE} noisy ($\alpha_{\mathrm{noise}}{=}0.5$) & \textbf{\texttt{G-bank}} (grad) & \textbf{97.05\%} & \textbf{78.14$\pm$0.37\%} & \textbf{72.36\%} & \textbf{97.91\%} & \textbf{8/8} (24.0) \\
mean thr.\ $32.98\%$ & \textbf{\texttt{H8}} ($\eta_S{=}1/8$) & 37.68\% & 35.04$\pm$0.30\% & 31.82\% & 37.49\% & \textbf{8/8} (30.5) \\
 & \texttt{Latest} / \texttt{H32} & 35.91 / 37.58\% & 35.75 / 28.44\% & 34.08 / 19.76\% & 35.62 / 35.73\% & \textbf{8/8} (33.0) / 2/8 (56.0) \\
\bottomrule
\end{tabularx}
\par\smallskip\raggedright\scriptsize Parentheses list mean recovery steps across recovered streams. \texttt{S\_frozen} collapses to $10.12\%$--$10.15\%$ (Dense) and $2.81\%$--$3.05\%$ (MoE) in Phase~$B$ ($0/8$ recovery), while retaining $A_2$ last-16 accuracy of $34.44\%/32.76\%$ (Dense) and $38.15\%/37.43\%$ (MoE).
\end{table}

\subsection{Study III-B (RQ4): Support-Free General-Domain Capability Preservation}
\label{sec:study3b}

We evaluated all six frozen confirmation checkpoints per track in support-free mode ($\mathcal{D}_{\mathrm{sup}}=\varnothing$, active $\alpha_{\mathrm{bridge}}>0$) paired item-by-item against the unmodified backbones (Table~\ref{tab:guard}):
(1)~On $n=320$ GSM8K problems sampled without replacement from the $7{,}345$ disjoint training items under $16$-token greedy decoding, both tracks record \textbf{0/320 union token changes ($E_i^{\mathrm{tok}}=0$) and 0/320 union degradations ($Z_i^{\mathrm{harm}}=0$)}. Conditioning on native-correct items alone ($13.44\%=43/320$ Dense; $52.50\%=168/320$ MoE) gives upper bounds of approximately $22.57\%$ and $11.42\%$ ($9.69\%$ / $2.57\%$ i.i.d.\ reference), whereas coupling $Z_i^{\mathrm{harm}}\le E_i^{\mathrm{tok}}$ bounds both unconditional perturbation and degradation across all $7{,}345$ items at $97/7{,}345$ ($\approx 1.32\% < 2.00\%$ at one-sided $98.75\%$ confidence, $\alpha_G/2=0.0125$ per track), consistent with Corollary~\ref{cor:trajectory}.
(2)~Across all $45$ eligible WikiText-103 test passages ($\le 2{,}000$ target tokens/passage, $79{,}751$ tokens total), checkpoint-mean $\Delta\mathrm{NLL}$ peaks at $\bm{+5.62\times 10^{-6}}$ on Dense and $\bm{+8.56\times 10^{-6}}$ on MoE, well below both the real-arithmetic envelopes ($2\varepsilon_{\mathrm{univ}}<6.29\times 10^{-3}$) and the $+0.05$ threshold ($270/270$ FP64 prefix checks passed per backbone).

\begin{table}[!t]
\centering
\caption{Study~III-B (RQ4) support-free capability preservation across all $6$ frozen confirmation checkpoints per track.}
\label{tab:guard}
\scriptsize
\setlength{\tabcolsep}{4.5pt}
\begin{tabularx}{\linewidth}{@{}l c c Y@{}}
\toprule
\textbf{Preservation Verification Metric} & \textbf{Dense-\texttt{r8} ($4.63\text{B}$)} & \textbf{MoE-\texttt{r11} ($25.23\text{B}$)} & \textbf{Statistical / Analytic Boundary} \\
\midrule
GSM8K native accuracy ($n{=}320$, $N_{\mathrm{pop}}{=}7{,}345$) & 13.44\% (43/320) & 52.50\% (168/320) & $16$-token direct-answer greedy prefix (disjoint pool) \\
\textbf{GSM8K union token changes (items)} $\downarrow$ & \textbf{0/320} & \textbf{0/320} & One-sided $98.75\%$ hypergeom.\ upper limit $1.32\%$ (rounded) \\
\textbf{GSM8K union degradations (items)} $\downarrow$ & \textbf{0/320} & \textbf{0/320} & Uncond.\ $1.32\%$, cond.\ $22.57\%$ / $11.42\%$ (rounded) \\
Real-arithmetic NLL envelope $\max 2\varepsilon_{\mathrm{univ}}$ & $5.57\times 10^{-3}$ & $6.28\times 10^{-3}$ & Prop.~\ref{prop:readout} evaluated in FP64 (real-arithmetic scope) \\
\textbf{WikiText-103 max checkpoint mean $\Delta\mathrm{NLL}$} $\downarrow$ & $\bm{+5.62\times 10^{-6}}$ & $\bm{+8.56\times 10^{-6}}$ & $45$ passages ($\le 2{,}000$ tok/passage, $79{,}751$ total); $\le +0.05$ \\
WikiText-103 max single-passage $\Delta\mathrm{NLL}$ $\downarrow$ & $+1.16\times 10^{-5}$ & $+2.01\times 10^{-5}$ & $270/270$ FP64 prefix checks passed per track \\
\bottomrule
\end{tabularx}
\end{table}

% ============================================================
% 6. Discussion, Limitations & Future Directions
% ============================================================
\section{Discussion, Limitations, and Future Directions}
\label{sec:discussion}

\subsection{Mechanistic Synthesis Across Frozen Dense and MoE Backbones}
Taken together, the symbolic and natural-language interventions delineate what each external pathway stores and when local updates suffice. Transplanting fast memory alters which initial state a query retrieves, whereas rebuilding cleared slow operators behind a fixed interface restores $100\%$ accuracy under paired feedback vs.\ $25.63\%$ (Dense) and $15.58\%$ (MoE) under shuffled targets, concentrating variance into lower rounded effective rank ($6$--$7$ vs.\ $11$) at identical $4\times 16\times 16$ capacity (Section~\ref{sec:study1}). Similarly, on the chat-templated MoE checkpoint, substituting training-phrasing operator and value vectors lifted fixed-weight three-hop accuracy from $16.66\%$ to $81.19\%$---and to $100.00\%$ once slot-aligned entity-key vectors were also substituted---demonstrating that cross-phrasing degradation arose from input feature geometry rather than co-processor capacity (Section~\ref{sec:study2}). Under fixed-port online rule switches, step-$1/8$ local averaging recovers reliably across all $32/32$ streams, while the online gradient bank achieves higher steady-state and cumulative accuracy; Proposition~\ref{prop:delta_contraction} traces this gap in a linear model to input-covariance distortion and shared-offset omission, motivating uncentered local residual Delta updates \citep{yang2025gated} as a direct next step.

\subsection{Scope Boundaries and Limitations}
\label{sec:scope}
\paragraph{Backbone and input conditioning.} Because the Dense-\texttt{r8} and MoE-\texttt{r11} pipelines differ simultaneously in model scale, sparsity, and input conditioning, isolating the standalone contribution of Polar/ZCA whitening vs.\ chat-template centering requires cross-evaluating both preprocessors on the same backbone. Furthermore, our composition benchmarks use eight discrete digit states, four named operators, and an explicit operator sequence; extending HeCo to open-ended multi-hop QA and long-horizon dialogue benchmarks such as HotpotQA, MuSiQue, LongBench, or LongMemEval \citep{yang2018hotpotqa,trivedi2022musique,bai2024longbench,wu2025longmemeval} requires learning latent operator selection and free-form span readout.

\paragraph{Generation budget and compute baselines.} The blind unseen-phrasing comparison evaluates native prompts under a $160$-token output budget; longer reasoning budgets, matched-parameter LoRA or cross-attention adapters, and dedicated single-tenant latency benchmarks are needed to characterize broader accuracy--compute trade-offs. Within HeCo, executing a three-hop query invokes two intermediate \texttt{lm\_head} projections for soft-value re-anchoring before emitting the final answer token.

\paragraph{Online streams and floating-point verification.} All online switching streams per backbone share the frozen seed-$17$ interface. Support-free evaluations cover $16$-token greedy prefixes on $320$ GSM8K items and up to $2{,}000$ target tokens per passage across $45$ WikiText-103 passages; Proposition~\ref{prop:readout} establishes an input-independent bound in exact real arithmetic, while finite-precision behavior is verified empirically on the tested prefixes.

\subsection{Future Direction: Triggered Deep Consolidation}
\label{sec:h5}
When frozen backbone representations collide across distinct targets, external slow memory alone cannot separate them linearly. Drawing on synaptic tagging-and-capture and reconsolidation \citep{frey1997synaptic,nader2000fear}, Appendix~\ref{app:trigger} formulates a three-tier \textbf{Triggered Deep Consolidation} protocol (Proposition~\ref{prop:consistency} and Figure~\ref{fig:h5}): routine bindings and same-coordinate rule shifts remain in zero-gradient Tier~1 surface memory, escalating to isolated Tier~3 adapter updates (e.g., LoRA \citep{hu2022lora}) with atomic rollback \emph{only} when persistent residual plateau, Beta-calibrated directional error consistency, representation collision, and verified feedback co-occur.

% ============================================================
% 7. Conclusion & Mandatory Conference Statements
% ============================================================
\section{Conclusion}
\label{sec:conclusion}

Separating episode-local bindings from reusable transition operators outside a $100\%$-frozen language model allows HeCo to reset episodic state between problems and rebuild or adapt slow operators from paired feedback behind a fixed interface. Trained solely on single-step examples, six frozen checkpoints per backbone compose three-step transitions in one output token on blind new-phrasing episodes ($43.73\%$ Dense, $94.15\%$ MoE vs.\ $0.27\%$ and $0.00\%$ for $160$-token native prompts) while leaving all $320$ support-free GSM8K greedy prefixes unchanged. Under unannounced online rule switches, step-$1/8$ local averaging recovers in every tested stream condition without an optimizer whereas an online gradient bank achieves higher cumulative accuracy, defining both the operational reliability of local fast--slow plasticity and concrete directions for residual Delta and triggered consolidation extensions.

\paragraph{Reproducibility Statement.}
Complete proofs of Propositions~\ref{prop:geometry}--\ref{prop:consistency} and Corollary~\ref{cor:trajectory} are given in Appendix~\ref{app:proofs} and~\ref{app:trigger}. Exact parameter counts, buffer footprints, MAC budgets, optimizer schedules, and all auxiliary loss equations appear in Appendix~\ref{app:implementation}. Partition isolation, fixed random seeds, sample sizes, and FP64 verification checks are detailed in Section~\ref{sec:setup} and Table~\ref{tab:datasets}.
\ifpreprint
Training/evaluation code, deterministic data generators, and frozen SHA-256 configuration manifests will be released under the MIT License upon publication at \url{https://github.com/cluster1900/transformer-crosstrans}.
\else
Training/evaluation code, deterministic data generators, and frozen SHA-256 configuration manifests are provided in the anonymized supplementary material and will be open-sourced under the MIT License.
\fi

\paragraph{Impact Statement.}
Confining feedback-driven plasticity to a $4\text{ KiB}$ external buffer lets practitioners inspect, snapshot, or reset adapted transition rules without altering frozen foundation-model weights. Our empirical safety checks cover $16$-token GSM8K prefixes and WikiText-103 likelihoods in support-free mode. When slow memory updates online from external feedback, corrupted or adversarial targets can propagate into subsequent predictions; authenticated feedback channels and transactional rollback gates (Appendix~\ref{app:trigger}) are therefore important safeguards for interactive deployment.

\paragraph{Generative AI Assistance Disclosure.}
Google Gemini assisted with experimental code implementation, manuscript drafting, and LaTeX formatting, and OpenAI Codex assisted with manuscript revision and verification of reported results.
\ifpreprint
The author bears sole academic responsibility for the research design, theoretical proofs, experimental execution, and reported results.
\else
The authors bear sole academic responsibility for the research design, theoretical proofs, experimental execution, and reported results.
\fi

% ============================================================
% References
% ============================================================
{\small\linespread{0.98}\selectfont
\setlength{\bibsep}{0.3pt}
\interlinepenalty=10000
\bibliographystyle{unsrtnat}
\bibliography{references_arxiv_en}
}

% ============================================================
% Appendices
% ============================================================
\clearpage
\appendix
\counterwithin{table}{section}
\counterwithin{figure}{section}

\section{Complete Mathematical Proofs}
\label{app:proofs}

\subsection{Expected Cross-Entropy Lower Bound and Three-Hop Net-Shift Polynomial}
\label{app:bayes}

Let $Y\in\mathcal{S}=\{0,\dots,7\}$ denote the true target state and $p_{\mathcal{S}}(\mathcal{I})=\sum_{y=0}^7 Q(y\mid\mathcal{I})>0$ (a.s.\ for finite logits) the probability mass placed by full-vocabulary predictor $Q(\cdot\mid\mathcal{I})$ on the eight digit tokens. Defining $\widetilde{Q}(y\mid\mathcal{I}) = Q(y\mid\mathcal{I})/p_{\mathcal{S}}(\mathcal{I})$ yields $Q(Y\mid\mathcal{I}) = p_{\mathcal{S}}(\mathcal{I})\widetilde{Q}(Y\mid\mathcal{I})$. Taking expectations of $-\ln Q(Y\mid\mathcal{I})$ and applying $\mathrm{KL}(P(\cdot\mid\mathcal{I})\,\|\,\widetilde{Q}(\cdot\mid\mathcal{I}))\ge 0$ gives $\mathbb{E}[-\ln Q(Y\mid\mathcal{I})] = \mathbb{E}[-\ln\widetilde{Q}(Y\mid\mathcal{I})] + \mathbb{E}[-\ln p_{\mathcal{S}}(\mathcal{I})] \ge \mathcal{H}(Y\mid\mathcal{I}) + \mathbb{E}[-\ln p_{\mathcal{S}}(\mathcal{I})]$.

For Study~II confirmation and unseen-phrasing three-hop queries, hop~$1$ samples shifts uniformly from $\{2,3\}$ and hops~$2,3$ sample independently and uniformly from $\{0,1,2,3\}$. Modulo~$8$, the net-shift generating polynomial in $\mathbb{Z}[z]/(z^8-1)$ is
\[
G(z) = (z^2+z^3)(1+z+z^2+z^3)^2
 \equiv 3 + z + z^2 + 3z^3 + 5z^4 + 7z^5 + 7z^6 + 5z^7 \pmod{z^8-1}.
\]
For dev queries (hop~$1\in\{0,1\}$), $z^{-2}G(z)$ cyclically permutes coefficients to $(1,3,5,7,7,5,3,1)$. Both vectors sum to $32$ with maximum coefficient $7$, establishing exact hidden-chain Bayes accuracy $7/32 = 21.875\%$ and conditional entropy $-\sum_{\nu=0}^7 \frac{c_\nu}{32}\ln\frac{c_\nu}{32} \approx 1.9055\text{ nat}$. \hfill$\square$

\subsection{Proof of Proposition~\ref{prop:geometry}}
\label{app:proof_geom}

\emph{Part~1.} For either Gram matrix, $\mathbf{1}_M$ is an eigenvector with eigenvalue $g_\parallel(c)$, and every vector orthogonal to $\mathbf{1}_M$ has eigenvalue $g_\perp(c)$. The nonzero eigenvalues of $\mathbf{F}_{\mathrm{eq}}^\top\mathbf{F}_{\mathrm{eq}}$ equal those of $M^{-1}\mathbf{G}_V\mathbf{G}_K$. Because the two Gram matrices share the same eigenspaces, their eigenvalues multiply within each subspace, and summing $s_\parallel^2+(M-1)s_\perp^2$ yields Eq.~\eqref{eq:aniso_norm}. Radial projection multiplies $\mathbf{F}_{\mathrm{eq}}$ by a positive scalar, preserving singular-value ratios.

\emph{Part~2.} Since $\mathbf{1}_M^\top\mathbf{X}_c=\mathbf{0}^\top$ and $\mathrm{rank}(\mathbf{X}_c)=M-1$, the columns of $\mathbf{Q}_{\mathrm{L},M-1}$ form an orthonormal basis of $\mathbf{1}_M^\perp$, hence $\mathbf{Q}_{\mathrm{L},M-1}\mathbf{Q}_{\mathrm{L},M-1}^\top = \mathbf{P}_{\mathbf{1}^\perp}$ and $\widehat{\mathbf{X}}_c\widehat{\mathbf{X}}_c^\top = \mathbf{P}_{\mathbf{1}^\perp}$, giving equal row norms $\sqrt{(M-1)/M}$ and off-diagonal cosine $-1/(M-1)$. For any $\mathbf{Z}\in\mathcal{F}$, $\|\mathbf{Z}-\mathbf{X}_c\|_F^2 = (M-1) + \|\mathbf{X}_c\|_F^2 - 2\operatorname{tr}(\bm{\Lambda}_{M-1}\mathbf{W}^\top)$ where $\mathbf{W}=\mathbf{Q}_{\mathrm{L},M-1}^\top\mathbf{Z}\mathbf{Q}_{\mathrm{R},M-1}$ satisfies $\|\mathbf{W}\|_2\le 1$, so $W_{ii}\le 1$ and $\operatorname{tr}(\bm{\Lambda}_{M-1}\mathbf{W}^\top)\le\sum_{i=1}^{M-1}\lambda_i = \operatorname{tr}(\widehat{\mathbf{X}}_c^\top\mathbf{X}_c)$. Because $\lambda_i>0$, equality forces $\mathbf{W}=\mathbf{I}_{M-1}$. Setting $\mathbf{Y}=\mathbf{Q}_{\mathrm{L},M-1}^\top\mathbf{Z}$ (which obeys $\mathbf{Y}\mathbf{Y}^\top=\mathbf{I}_{M-1}$ and $\mathbf{Z}=\mathbf{Q}_{\mathrm{L},M-1}\mathbf{Y}$ since $\mathbf{1}_M^\top\mathbf{Z}=\mathbf{0}^\top$), $\|\mathbf{Y}-\mathbf{Q}_{\mathrm{R},M-1}^\top\|_F^2 = 2(M-1)-2\operatorname{tr}(\mathbf{Y}\mathbf{Q}_{\mathrm{R},M-1})=0$, establishing uniqueness $\mathbf{Z}=\widehat{\mathbf{X}}_c$.

\emph{Part~3.} For unit centered equiangular keys ($\mathbf{a}_j^\top\mathbf{a}_i=-1/(M-1)$ for $j\neq i$) and centered values ($\sum_j\mathbf{b}_j=\mathbf{0}$), $\mathbf{F}_{\mathrm{eq}}\mathbf{a}_i = M^{-1/2}\big(\mathbf{b}_i - \frac{1}{M-1}(\mathbf{0}-\mathbf{b}_i)\big) = \frac{\sqrt{M}}{M-1}\mathbf{b}_i$. Under independent zero-mean isotropic unit keys in $\mathbb{R}^r$ ($\mathbb{E}[(\mathbf{a}_j^\top\mathbf{a}_i)^2]=1/r$) and unit values with $2$ consecutive writes per item, item~$i$ carries total weight $w_i \propto 1$ (equal-weight) or $w_i \propto (\lambda+\lambda^0)\lambda^{2(M-i)}$ (decay $\lambda$), giving $\mathrm{SIR}_i = r w_i^2 / \sum_{j\neq i} w_j^2$; substituting $i=1$ yields $\mathrm{SIR}_{\mathrm{eq}}=r/(M-1)$ and $\mathrm{SIR}_{\mathrm{dec}}^{(1)} = r\frac{\lambda^{4(M-1)}(1-\lambda^4)}{1-\lambda^{4(M-1)}}$. \hfill$\square$

\subsection{Proofs of Propositions~\ref{prop:ema} and \ref{prop:step} (and Remark~\ref{rem:bias_shift})}
\label{app:proof_ema}

With $0^0=1$, unrolling $\mathbf{S}_t = a\mathbf{S}_{t-1}+\eta\mathbf{D}_t$ ($a=1-\eta\in[0,1)$) yields $\mathbf{S}_t = a^t\mathbf{S}_0 + \eta\sum_{\kappa=1}^t a^{t-\kappa}\mathbf{D}_\kappa$. Convexity of $\mathcal{B}_F(0,c_S)$ keeps $\|\mathbf{S}_t\|_F\le c_S$ for all $t$ in real arithmetic. For deterministic $\mathbf{S}_0$, substituting $\mathbf{D}_\kappa=\mathbf{S}_*+\mathbf{B}+\mathbf{E}_\kappa$ and $\eta\sum_{\kappa=1}^t a^{t-\kappa}=1-a^t$ gives $\mathbb{E}[\mathbf{S}_t-\mathbf{S}_*]=a^t(\mathbf{S}_0-\mathbf{S}_*)+(1-a^t)\mathbf{B}$ and $\mathbf{S}_t-\mathbb{E}[\mathbf{S}_t]=\eta\sum_{\kappa=1}^t a^{t-\kappa}\mathbf{E}_\kappa$. Setting $u=t-i$, $w=t-j$, $h=|u-w|$, absolute summability ($\sum_{u,w}|a^{u+w}\rho_e^{|u-w|}|\le \eta^{-2}<\infty$ for all $\rho_e\in[-1,1]$ since $|a\rho_e|\le a<1$) justifies taking $t\to\infty$:
\[
V_\infty
 = \sigma_E^2\eta^2\!\left[\sum_{u=0}^\infty a^{2u} + 2\sum_{u=0}^\infty a^{2u}\sum_{h=1}^\infty (a\rho_e)^h\right]
 = \frac{\sigma_E^2\eta^2}{1-a^2}\!\left(1 + \frac{2a\rho_e}{1-a\rho_e}\right)
 = \sigma_E^2\,\frac{\eta}{2-\eta}\,\frac{1+a\rho_e}{1-a\rho_e}.
\]

For Proposition~\ref{prop:step}, pre-shift steady state has mean $\mathbf{T}_{\mathrm{old}}$ and variance $V_0=\frac{\eta}{2-\eta}\sigma_E^2$. Under independent noise of equal energy $\sigma_E^2$, $V_t=a^2V_{t-1}+\eta^2\sigma_E^2\equiv V_0$, while mean error is $a^t(\mathbf{T}_{\mathrm{old}}-\mathbf{T}_{\mathrm{new}})$, giving $R_\eta(t)=a^{2t}\Delta_{\mathrm{shift}}^2 + V_0$ and Eq.~\eqref{eq:shift_thresh}. With nonzero biases $\mathbf{B}_{\mathrm{old}},\mathbf{B}_{\mathrm{new}}$ and noise energies $\sigma_{E,\mathrm{old}}^2, \sigma_{E,\mathrm{new}}^2$, mean error becomes $a^t\bm{\Delta}_{\mathrm{eff}} + \mathbf{B}_{\mathrm{new}}$, expanding to $R_\eta(t) = a^{2t}\|\bm{\Delta}_{\mathrm{eff}}\|_{\mathbf{Q}}^2 + 2a^t\langle\bm{\Delta}_{\mathrm{eff}},\mathbf{B}_{\mathrm{new}}\rangle_{\mathbf{Q}} + \|\mathbf{B}_{\mathrm{new}}\|_{\mathbf{Q}}^2 + \frac{\eta}{2-\eta}(a^{2t}\sigma_{E,\mathrm{old}}^2 + (1-a^{2t})\sigma_{E,\mathrm{new}}^2)$ (Remark~\ref{rem:bias_shift}). Conditioning on $\mathcal{H}_{t-1}$ gives $R(\eta) = (1-\eta)^2\mathcal{E}_{\mathrm{prev}} + \eta^2\sigma_E^2 + 2\eta(1-\eta)\kappa_{AE}$, minimized on $[0,1]$ by $\eta^*$. \hfill$\square$

\subsection{Proofs of Proposition~\ref{prop:readout}, Corollary~\ref{cor:trajectory}, and Proposition~\ref{prop:delta_contraction}}

\emph{Proposition~\ref{prop:readout} and Corollary~\ref{cor:trajectory}.} When $\mathbf{F}_{AB}=\mathbf{0}$, $\|\mathbf{a}_B(\mathbf{h})\|_2\le 1$, $\bm{\omega}(\mathbf{h})\in\Delta^3$, and $\mathbf{M}_{BC}(\mathbf{h})=\gamma(\mathbf{h})\sum_{b=0}^3\omega_b(\mathbf{h})\mathbf{M}_b$ obeys $\gamma(\mathbf{h})\in(0,1]$ and $\|\mathbf{M}_{BC}(\mathbf{h})\|_2\le f_{\mathrm{cap}}$. Because $\mathbf{D}_C,\mathbf{U},\mathbf{W}_{\mathrm{head}}$ are bias-free, applying Cauchy--Schwarz via both convex-combination and operator-norm bounds to $\Delta z_v(\mathbf{h})=\alpha_{\mathrm{bridge}}s_{\mathrm{msg}}\mathbf{w}_v^\top\mathbf{U}\mathbf{D}_C\mathbf{M}_{BC}(\mathbf{h})\mathbf{a}_B(\mathbf{h})$, taking the tighter bound per $v$, maximizing over $\mathcal{V}$, and invoking $0<\phi'(z)=\operatorname{sech}^2(z/30)\le 1$ yields $\|\Delta\bm{\ell}(\mathbf{h})\|_\infty\le\varepsilon_{\mathrm{univ}}$. Applying the mean-value theorem to $\mathrm{LSE}(\bm{\ell})=\ln\sum_v e^{\ell_v}$ ($\nabla\mathrm{LSE}\in\Delta^{V-1}$) gives $\min_v\Delta\ell_v \le \mathrm{LSE}(\bm{\ell}+\Delta\bm{\ell})-\mathrm{LSE}(\bm{\ell}) \le \max_v\Delta\ell_v$, hence $|\Delta\mathrm{NLL}|\le \max_v\Delta\ell_v - \min_v\Delta\ell_v \le 2\varepsilon_{\mathrm{univ}}$. For Corollary~\ref{cor:trajectory}, by induction on $\ell$: given prefix $<\ell$, native argmax $v^*$ vs.\ $v\neq v^*$ gives $\ell_{v^*}^{\mathrm{act}}-\ell_v^{\mathrm{act}} = (\ell_{v^*}^{\mathrm{nat}}-\ell_v^{\mathrm{nat}}) + (\Delta\ell_{v^*}-\Delta\ell_v) \ge (\ell_{(1),\ell}^{\mathrm{nat}}-\ell_{(2),\ell}^{\mathrm{nat}}) - 2\varepsilon_{\mathrm{univ}} > 0$.

\emph{Proposition~\ref{prop:delta_contraction}.} Under the stated independent-episode and routing assumptions with $\mu_e=1$, $\mathbb{E}[(\mathbf{b}_{e,q}-\bar{\mathbf{b}}_{-(e,e'')})(\mathbf{a}_{e,q}-\bar{\mathbf{a}}_{-(e,e'')})^\top] = \operatorname{Cov}(\mathbf{b},\mathbf{a}) + \frac{1}{B_{\mathrm{ep}}-2}\operatorname{Cov}(\bar{\mathbf{b}}_{\mathrm{ep}},\bar{\mathbf{a}}_{\mathrm{ep}})$. Under zero episode-mean covariance, $\operatorname{Cov}(\mathbf{b},\mathbf{a}) = \mathbf{M}_*\bm{\Sigma}_a$, yielding $\mathbf{S}_{\mathrm{Heb}}^\infty = \beta_j\mathbf{M}_*\bm{\Sigma}_a$ and Eq.~\eqref{eq:hebb_bias}. If $\bar{\mathbf{a}}\perp\mathrm{range}(\bm{\Sigma}_a)$, $\bm{\Sigma}_a\bar{\mathbf{a}}=\mathbf{0}\implies \mathbf{S}_{\mathrm{Heb}}^\infty\bar{\mathbf{a}}=\mathbf{0}$. For Eq.~\eqref{eq:delta_rule}, subtracting $\mathbf{S}_*$ gives $\bm{\Delta}_{t+1} = \bm{\Delta}_t(\mathbf{I}_r-\eta_t\mathbf{a}_t\mathbf{a}_t^\top) + \eta_t\bm{\zeta}_t\mathbf{a}_t^\top$. Expanding $\|\bm{\Delta}_{t+1}\|_F^2$ with $\bm{\zeta}_t=\mathbf{0}$ yields $\|\bm{\Delta}_t\|_F^2 - 2\eta_t\|\bm{\Delta}_t\mathbf{a}_t\|_2^2 + \eta_t^2\|\mathbf{a}_t\|_2^2\|\bm{\Delta}_t\mathbf{a}_t\|_2^2$. For $\|\mathbf{a}_t\|_2=1$ and constant $\eta\in(0,2)$, $\mathbb{E}[\bm{\zeta}_t\mid\mathbf{a}_t]=\mathbf{0}$ gives $\mathbb{E}[\|\bm{\Delta}_{t+1}\mathbf{P}_{\mathcal{U}}\|_F^2\mid\bm{\Delta}_t] = \|\bm{\Delta}_t\mathbf{P}_{\mathcal{U}}\|_F^2 - \eta(2-\eta)\operatorname{tr}(\bm{\Delta}_t\mathbf{C}_a\bm{\Delta}_t^\top) + \eta^2\sigma_\zeta^2 \le (1-\eta(2-\eta)\lambda_{\min}^+(\mathbf{C}_a))\|\bm{\Delta}_t\mathbf{P}_{\mathcal{U}}\|_F^2 + \eta^2\sigma_\zeta^2$; unrolling gives Eq.~\eqref{eq:delta_mse}. \hfill$\square$

\section{Implementation Budget, Parameter Accounting, and Exact Training Objectives}
\label{app:implementation}

Table~\ref{tab:app_params} details exact backbone sizes, external interface parameter counts, slow-state memory footprints, and multiply--accumulate (MAC) budgets.

\begin{table}[!htbp]
\centering
\caption{Parameter counts, FP32 memory buffers, and multiply--accumulate (MAC) budgets ($d=128, d_{\mathrm{ffn}}=512, r=16, J=4$).}
\label{tab:app_params}
\scriptsize
\setlength{\tabcolsep}{4.2pt}
\begin{tabularx}{\linewidth}{@{}l r r Y@{}}
\toprule
\textbf{Accounting Item} & \textbf{Dense ($4.63\text{B}$)} & \textbf{MoE ($25.23\text{B}$)} & \textbf{Architectural \& Budget Notes} \\
\midrule
Loaded frozen backbone parameters & $4{,}628{,}569{,}344$ ($9.26\text{ GB}$) & $25{,}233{,}141{,}760$ ($50.47\text{ GB}$) & BF16 footprint in parentheses; $100\%$ frozen \\
Backbone single-sequence MAC ($L_{\mathrm{seq}}{=}2048$) & $4.069\times 10^{12}$ & $6.809\times 10^{12}$ & MoE routes $8/128$ experts/token ($95.25\%$ active util.) \\
\texttt{R0} / HeCo (\texttt{C00--C11}) parameters & $1{,}987{,}588$ / $1{,}989{,}124$ & $2{,}642{,}948$ / $2{,}644{,}484$ & HeCo is $0.043\%$ (Dense) / $0.010\%$ (MoE) \\
\texttt{G4} interface + gradient slow bank & $1{,}995{,}268$ ($+6{,}144$) & $2{,}650{,}628$ ($+6{,}144$) & Identical $4\times 16\times 16$ slow-bank capacity to HeCo \\
Slow memory $\mathbf{S}$ FP32 buffer & $24{,}576\text{ B}$ ($24\text{ KiB}$) & $24{,}576\text{ B}$ ($24\text{ KiB}$) & Active $\mathbf{S}_{BC}$ is $4\text{ KiB}$; optimizer momentum $0\text{ B}$ \\
1-hop episode active region linear MAC & $28{,}311{,}552$ & $28{,}311{,}552$ & $72$ active region calls (all-active upper bound $37.75\text{M}$) \\
Per-query \texttt{lm\_head} single-call MAC & $4.027\times 10^8$ & $7.382\times 10^8$ & Inference: $1$ call (1-hop), $3$ calls (3-hop); train: $2$ calls \\
\bottomrule
\end{tabularx}
\end{table}

Static interface training uses AdamW \citep{loshchilov2019decoupled} (peak learning rate $10^{-3}$, $\beta_1=0.9, \beta_2=0.999$, weight decay $0.01$, gradient-norm clip $1.0$, $102$-step linear warmup followed by cosine decay to $10^{-4}$) for $2{,}048$ optimizer steps ($2$ epochs over $16{,}384$ single-hop episodes, $B_{\mathrm{ep}}=16$, $Q=8$ queries/episode). Let $\mathbf{A}_{B,e}^{\mathrm{val}},\mathbf{B}_{B,e}^{\mathrm{val}},\mathbf{B}_{C,e}^{\mathrm{tgt}}\in\mathbb{R}^{8\times 16}$ denote episode-$e$ round-$0$ state-value ports, $\mathbf{A}_{A,e}^{\mathrm{key}},\mathbf{A}_{A,m}^{\mathrm{rand}}\in\mathbb{R}^{8\times 16}$ entity-key ports and $n_{\mathrm{rand}}=8$ step-seeded random rank-$7$ Parseval tight-frame key ports, $\mathbf{h}_{\mathrm{read},e,q}=\mathbf{h}_{\mathrm{query},e,q}^{\mathrm{frozen}}+\frac{1}{2}s_{\mathrm{msg}}\mathbf{U}\mathbf{D}_C\mathbf{b}_{C,e,q}^{\mathrm{tgt}}$, $\mathcal{L}_{\mathrm{op}}$ the cross-entropy loss of operator router $\bm{\omega}(O_{e,q})$ against operator index $O_{e,q}$, and $\operatorname{sg}(\cdot)$ stop-gradient. The auxiliary losses are:
\begin{align*}
\mathcal{L}_{\mathrm{readout}} &= \frac{1}{B_{\mathrm{ep}}Q}\sum_{e,q}\mathrm{CE}\!\big(\operatorname{lm\_head}(\mathbf{h}_{\mathrm{read},e,q}), y_{e,q}\big), &
\mathcal{L}_{\mathrm{relay}} &= \frac{1}{B_{\mathrm{ep}}Q}\sum_{e,q}\mathrm{CE}\!\left(\frac{\mathbf{A}_{B,e}^{\mathrm{val}}\mathbf{a}_{B,e,q}}{0.15}, v_{e,q}\right),\\
\mathcal{L}_{\mathrm{align}} &= \frac{1}{B_{\mathrm{ep}}Q}\sum_{e,q}\Big(1 - \mathbf{a}_{B,e,q}^\top\operatorname{sg}\!\big(\mathbf{A}_{B,e}^{\mathrm{val}}[v_{e,q}]\big)\Big), &
\mathcal{L}_{\mathrm{Gram}} &= \sum_{\mathbf{M}\in\mathcal{P}_{\mathrm{track}}}\frac{1}{64 n_{\mathbf{M}}}\sum_{m=1}^{n_{\mathbf{M}}}\|\mathbf{M}_m\mathbf{M}_m^\top - \mathbf{I}_8\|_F^2,\\
\mathcal{L}_{\mathrm{tpl}} &= \frac{1}{24 B_{\mathrm{ep}}}\sum_{\mathbf{M}\in\mathcal{P}_{\mathrm{val}}}\sum_{e=1}^{B_{\mathrm{ep}}}\sum_{v=0}^7\big(1-\mathbf{M}_{e,v}^\top\bar{\mathbf{p}}_v(\mathbf{M})\big), &
\mathcal{L}_{\mathrm{iso}} &= \frac{1}{3d^2}\sum_{j\in\{A,B,C\}}\left\|\frac{d\,\mathbf{P}_j\mathbf{P}_j^\top}{\operatorname{tr}(\mathbf{P}_j\mathbf{P}_j^\top)}-\mathbf{I}_d\right\|_F^2,
\end{align*}
where $\mathcal{P}_{\mathrm{Dense}}=\{\mathbf{A}_B^{\mathrm{val}},\mathbf{B}_C^{\mathrm{tgt}}\}$, $\mathcal{P}_{\mathrm{MoE}}=\{\mathbf{A}_B^{\mathrm{val}},\mathbf{B}_B^{\mathrm{val}},\mathbf{B}_C^{\mathrm{tgt}},\mathbf{A}_A^{\mathrm{key}},\mathbf{A}_A^{\mathrm{rand}}\}$, $\mathcal{P}_{\mathrm{val}}=\{\mathbf{A}_B^{\mathrm{val}},\mathbf{B}_B^{\mathrm{val}},\mathbf{B}_C^{\mathrm{tgt}}\}$, $\bar{\mathbf{p}}_v(\mathbf{M})=\operatorname{sg}(\sum_{e'}\mathbf{M}_{e',v}/\|\sum_{e'}\mathbf{M}_{e',v}\|_2)$, and $\mathbf{A}_{B,e}^{\mathrm{val}}$ is stop-gradiented in Study~I and unlocked in Study~II. Composite training objectives are
\[
\mathcal{L}_{\mathrm{I}} = \mathcal{L}_{\mathrm{task}} + 0.5\mathcal{L}_{\mathrm{readout}} + 0.25\mathcal{L}_{\mathrm{op}} + 0.5\mathcal{L}_{\mathrm{relay}},\qquad
\mathcal{L}_{\mathrm{II}} = \mathcal{L}_{\mathrm{I}} + \mathcal{L}_{\mathrm{align}} + 2\mathcal{L}_{\mathrm{Gram}} + 0.5\,\mathbb{I}_{\mathrm{MoE}}\!\left(\mathcal{L}_{\mathrm{tpl}} + 0.05\mathcal{L}_{\mathrm{iso}}\right).
\]

\section{Auxiliary Metrics and Extended Empirical Results}
\label{app:metrics}

In Study~I, alongside primary unmasked full-vocabulary exact match, we report $8$-digit candidate accuracy $L$, distractor-replacement consistency $P$ (holding the queried entity, initial state, and operator fixed while replacing the other seven support entries with a donor episode, scoring $1$ only when both original and perturbed predictions are correct), composite score $C = 0.6L + 0.4P$, and candidate NLL normalized over the eight digit tokens. Spectral-entropy effective rank \citep{roy2007effective} stacks the four $16\times 16$ slow matrices into a $64\times 16$ matrix, normalizes singular values $>10^{-6}$ via $\hat{\sigma}_i = \sigma_i / \sum_j \sigma_j$, and computes $\exp(-\sum_i \hat{\sigma}_i\ln\hat{\sigma}_i)$ (zero matrices have effective rank $0$). Table~\ref{tab:app_v1_full} reports full Study~I dev, held-out, and $3$-seed replication results; Table~\ref{tab:app_v1_multihop} reports single-seed (seed~$17$) exploratory multi-hop propagation probes ($k\in\{2,3,4\}$).

\begin{table}[!hb]
\centering
\caption{Extended Study~I symbolic single-hop development, held-out ($1{,}024$ episodes each), and $3$-seed replication results.}
\label{tab:app_v1_full}
\scriptsize
\setlength{\tabcolsep}{3.5pt}
\begin{tabularx}{\linewidth}{@{}l Y c c c c c@{}}
\toprule
\textbf{Backbone} & \textbf{Condition} & \textbf{Dev FV ($C$)} & \textbf{Cand.\ NLL} & \textbf{Held-Out FV ($C$)} & \textbf{3-Seed Mean $\pm$ SD} & \textbf{Eff.\ Rank} \\
\midrule
\textbf{Dense} & In-context prompt & 26.95\% (24.07\%) & --- & 27.69\% (25.13\%) & --- & --- \\
 & \texttt{R0/C00/C10} & 12.71/12.45/12.45\% & 3.27/2.08/2.08 & 12.40/12.40/12.38\% & 12.37$\pm$0.38\% (\texttt{R0}) & 0,0,0 \\
 & \texttt{C01} (\texttt{r2}, pre-cal.) & 11.95\% (11.86\%) & 2.080 & --- & --- & 0 \\
 & \texttt{C01} (\texttt{r3}, calibrated) & 25.38\% (23.70\%) & 1.390 & 24.67\% (22.81\%) & 24.67$\pm$0.90\% & 0,0,0 \\
 & \textbf{HeCo (\texttt{C11})} & \textbf{100.00\%} (100.00\%) & $6.1\times 10^{-4}$ & \textbf{100.00\%} (100.00\%) & \textbf{100.00$\pm$0.00\%} & 7,7,6 \\
 & \textbf{\texttt{G4} (gradient)} & \textbf{100.00\%} (100.00\%) & $4.7\times 10^{-4}$ & \textbf{100.00\%} (100.00\%) & \textbf{100.00$\pm$0.00\%} & 11,11,11 \\
\midrule
\textbf{MoE} & In-context prompt & 0.15\% (10.43\%) & --- & 0.24\% (10.56\%) & --- & --- \\
 & \texttt{R0/C00/C10} & 0.00/12.45/12.45\% & 3.68/2.08/2.08 & 0.00/12.33/12.38\% & 0.00$\pm$0.00\% (\texttt{R0}) & 0,0,0 \\
 & \texttt{C01} (fast only) & 24.52\% (23.85\%) & 1.394 & 24.76\% (23.80\%) & 24.69$\pm$0.23\% & 0,0,0 \\
 & \textbf{HeCo (\texttt{C11})} & \textbf{100.00\%} (100.00\%) & $2.8\times 10^{-4}$ & \textbf{100.00\%} (100.00\%) & \textbf{100.00$\pm$0.00\%} & 7,6,7 \\
 & \textbf{\texttt{G4} (gradient)} & \textbf{100.00\%} (100.00\%) & $1.8\times 10^{-4}$ & \textbf{100.00\%} (100.00\%) & \textbf{100.00$\pm$0.00\%} & 11,11,11 \\
\bottomrule
\end{tabularx}
\par\smallskip\raggedright\scriptsize Parentheses show composite score $C$. In-context prompts evaluate $2$ queries/episode; external memory evaluates all $8$. Effective rank lists seeds $17,29,43$ (merged row reports \texttt{R0}).
\end{table}

\begin{table}[!hb]
\centering
\caption{Single-seed (seed~$17$) exploratory multi-hop propagation probes on symbolic single-hop checkpoints (unmasked full-vocabulary exact match).}
\label{tab:app_v1_multihop}
\scriptsize
\setlength{\tabcolsep}{3.5pt}
\begin{tabularx}{\linewidth}{@{}l l c c c c Y@{}}
\toprule
\textbf{Backbone} & \textbf{Propagation Mode} & \textbf{Models} & \textbf{$k{=}2$} & \textbf{$k{=}3$} & \textbf{$k{=}4$} & \textbf{Observation} \\
\midrule
\textbf{Dense} & Soft re-anchor (same op) & HeCo / \texttt{G4} & \textbf{93.82} / 88.07\% & \textbf{84.07} / 75.21\% & \textbf{74.58} / 62.71\% & HeCo leads for all $k$ \\
 & Soft re-anchor (hetero.\ chain) & HeCo / \texttt{G4} & \textbf{93.88} / 87.19\% & \textbf{85.30} / 69.79\% & \textbf{77.98} / 57.29\% & HeCo leads for all $k$ \\
 & Continuous \texttt{latent\_port} & HeCo / \texttt{G4} & \textbf{74.63} / 56.42\% & 36.61 / \textbf{43.26}\% & 25.02 / \textbf{25.23}\% & Sharp drift to $\approx 25\%$ ($k{=}4$) \\
\midrule
\textbf{MoE} & Soft re-anchor (same op) & HeCo / \texttt{G4} & 75.39 / \textbf{78.38}\% & \textbf{72.16} / 68.95\% & \textbf{65.70} / 62.74\% & Cand.\ $C$ ($k{=}4$): \texttt{G4} 80.94\% vs.\ 78.32\% \\
 & Soft re-anchor (hetero.\ chain) & HeCo / \texttt{G4} & 74.61 / \textbf{78.53}\% & 70.35 / \textbf{72.22}\% & 64.16 / \textbf{65.41}\% & \texttt{G4} leads for all $k$ \\
 & Continuous \texttt{latent\_port} & HeCo / \texttt{G4} & \textbf{71.78} / 62.88\% & \textbf{36.90} / 25.35\% & \textbf{37.59} / 18.76\% & Strong drift vs.\ $2$-hop \\
\bottomrule
\end{tabularx}
\end{table}

\clearpage
\section{Triggered Deep Consolidation Theory and Falsifiable Protocol}
\label{app:trigger}

To separate persistent structural representation collisions from zero-mean noise before invoking any adapter gradient step in the future-work framework of Section~\ref{sec:h5}, we establish the directional error-consistency law and propose the following evaluation.

\begin{proposition}[Directional Error Consistency, Beta Null Calibration, and AR(1) Inflation]
\label{prop:consistency}
Let $m\ge 2$ local innovations satisfy $\bm{\delta}_i = \bm{\mu} + \bm{\xi}_i \in \mathbb{R}^p$ with $\mathbb{E}\bm{\xi}_i=\mathbf{0}$, $\mathbb{E}\|\bm{\xi}_i\|_2^2=\sigma^2>0$, and $\mathbb{E}[\bm{\xi}_i^\top\bm{\xi}_j]=0$ ($i\neq j$). For $\overline{\bm{\delta}}=m^{-1}\sum_i\bm{\delta}_i$, $M_2=m^{-1}\sum_i\|\bm{\delta}_i\|_2^2$, $\mathrm{SNR}=\|\bm{\mu}\|_2^2/\sigma^2$, and $\rho=\|\overline{\bm{\delta}}\|_2^2/M_2\in[0,1]$ ($M_2>0$):
\begin{equation}
\rho^* \triangleq \frac{\mathbb{E}\|\overline{\bm{\delta}}\|_2^2}{\mathbb{E}[M_2]} = \frac{\mathrm{SNR} + 1/m}{\mathrm{SNR} + 1},
\qquad\text{and}\qquad
\mathbb{E}[\rho] - \rho^* = -\frac{\operatorname{Cov}(\rho, M_2)}{\mathbb{E}[M_2]}.
\label{eq:rho_thm}
\end{equation}
Under Gaussian null noise $\bm{\xi}_i\stackrel{\mathrm{i.i.d.}}{\sim}\mathcal{N}(\mathbf{0},\frac{\sigma^2}{p}\mathbf{I}_p)$ ($\bm{\mu}=\mathbf{0}$), Cochran's theorem gives $\rho \sim \mathrm{Beta}\!\big(\frac{p}{2}, \frac{(m-1)p}{2}\big) \perp M_2$ ($\mathbb{E}[\rho]=1/m$, exact threshold $\rho_{\mathrm{thr}}(\alpha)=F_{\mathrm{Beta}}^{-1}(1-\alpha)$). Under the alternative AR(1) null covariance $\mathbb{E}[\bm{\xi}_i^\top\bm{\xi}_j]=\sigma^2\rho_\xi^{|i-j|}$ with $|\rho_\xi|<1$, the null ratio of expected energies $\rho^*$ becomes $\frac{1}{m}\!\left[1+\frac{2\rho_\xi}{1-\rho_\xi}\big(1-\frac{1-\rho_\xi^m}{m(1-\rho_\xi)}\big)\right]$.
\end{proposition}

\emph{Proof.} Under uncorrelated zero-mean noise, $\mathbb{E}\|\overline{\bm{\delta}}\|_2^2 = \|\bm{\mu}\|_2^2 + \sigma^2/m$ and $\mathbb{E}[M_2]=\|\bm{\mu}\|_2^2+\sigma^2$, giving $\rho^*$; expanding $\operatorname{Cov}(\rho,M_2)=\mathbb{E}[\rho M_2]-\mathbb{E}[\rho]\mathbb{E}[M_2]$ yields $\mathbb{E}[\rho]-\rho^* = -\operatorname{Cov}(\rho,M_2)/\mathbb{E}[M_2]$. Under $\bm{\mu}=\mathbf{0}$ and $\bm{\xi}_i\stackrel{\mathrm{i.i.d.}}{\sim}\mathcal{N}(\mathbf{0},\frac{\sigma^2}{p}\mathbf{I}_p)$, Cochran's theorem decomposes $m M_2 = S_1 + S_2$ with independent $S_1 = m\|\overline{\bm{\delta}}\|_2^2 \sim \frac{\sigma^2}{p}\chi^2_p$ and $S_2 = \sum_i\|\bm{\delta}_i-\overline{\bm{\delta}}\|_2^2 \sim \frac{\sigma^2}{p}\chi^2_{(m-1)p}$, so $\rho = S_1/(S_1+S_2)\sim\mathrm{Beta}(\frac{p}{2},\frac{(m-1)p}{2})\perp M_2$. Under AR(1) covariance, $\mathbb{E}\|\overline{\bm{\xi}}\|_2^2 = \frac{\sigma^2}{m}\!\left[1+\frac{2\rho_\xi}{1-\rho_\xi}\big(1-\frac{1-\rho_\xi^m}{m(1-\rho_\xi)}\big)\right]$. \hfill$\square$

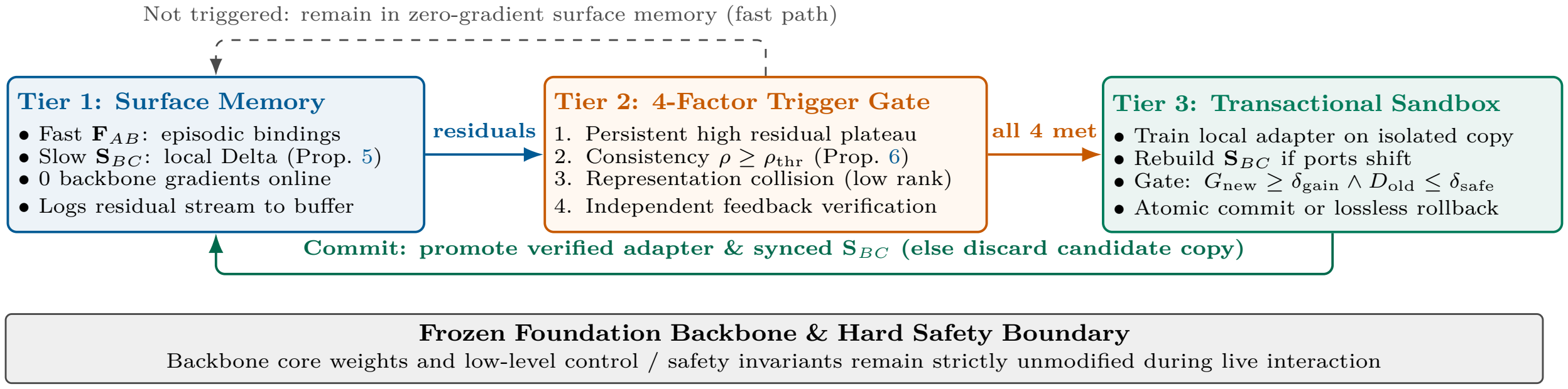
\begin{figure}[!htbp]
\centering
\resizebox{0.97\linewidth}{!}{%
\begin{tikzpicture}[font=\footnotesize, >=Latex]
  \node[draw=cbBlue, thick, rounded corners=3pt, fill=cbBlue!7, text width=4.65cm, minimum height=1.82cm, align=left] (t1) at (0, 0) {
    {\bfseries\color{cbBlue} Tier 1: Surface Memory}\\[2pt]
    \scriptsize $\bullet$ Fast $\mathbf{F}_{AB}$: episodic bindings\\[-1pt]
    \scriptsize $\bullet$ Slow $\mathbf{S}_{BC}$: local Delta (Prop.~\ref{prop:delta_contraction})\\[-1pt]
    \scriptsize $\bullet$ $0$ backbone gradients online\\[-1pt]
    \scriptsize $\bullet$ Logs residual stream to buffer
  };

  \node[draw=cbOrange, thick, rounded corners=3pt, fill=cbWarnBg, text width=4.95cm, minimum height=1.82cm, align=left] (t2) at (6.45, 0) {
    {\bfseries\color{cbOrange} Tier 2: 4-Factor Trigger Gate}\\[2pt]
    \scriptsize 1. Persistent high residual plateau\\[-1pt]
    \scriptsize 2. Consistency $\rho \ge \rho_{\mathrm{thr}}$ (Prop.~\ref{prop:consistency})\\[-1pt]
    \scriptsize 3. Representation collision (low rank)\\[-1pt]
    \scriptsize 4. Independent feedback verification
  };

  \node[draw=cbGreen, thick, rounded corners=3pt, fill=cbGreen!8, text width=5.15cm, minimum height=1.82cm, align=left] (t3) at (13.10, 0) {
    {\bfseries\color{cbGreen} Tier 3: Transactional Sandbox}\\[2pt]
    \scriptsize $\bullet$ Train local adapter on isolated copy\\[-1pt]
    \scriptsize $\bullet$ Rebuild $\mathbf{S}_{BC}$ if ports shift\\[-1pt]
    \scriptsize $\bullet$ Gate: $G_{\mathrm{new}}\ge\delta_{\mathrm{gain}} \wedge D_{\mathrm{old}}\le\delta_{\mathrm{safe}}$\\[-1pt]
    \scriptsize $\bullet$ Atomic commit or lossless rollback
  };

  \draw[->, thick, cbBlue] (t1.east) -- node[above=2pt, font=\scriptsize\bfseries, text=cbBlue] {residuals} (t2.west);
  \draw[->, thick, cbOrange] (t2.east) -- node[above=2pt, font=\scriptsize\bfseries, text=cbOrange] {all 4 met} (t3.west);

  \draw[->, cbGray, dashed, semithick, rounded corners=3pt]
    (t2.north) -- ++(0, 0.42) -| node[pos=0.25, above=1pt, font=\scriptsize, text=cbGray] {Not triggered: remain in zero-gradient surface memory (fast path)} (t1.north);

  \draw[->, cbGreen!85!black, thick, rounded corners=3pt]
    (t3.south) -- ++(0, -0.48) -| node[pos=0.25, above=1pt, font=\scriptsize\bfseries, text=cbGreen!85!black] {Commit: promote verified adapter \& synced $\mathbf{S}_{BC}$ (else discard candidate copy)} (t1.south);

  \node[draw=cbGray, semithick, rounded corners=2pt, fill=cbGray!9, text width=17.80cm, minimum height=0.60cm, align=center] at (6.55, -2.28) {
    \textbf{Frozen Foundation Backbone \& Hard Safety Boundary}\\[-1pt]
    \scriptsize Backbone core weights and low-level control / safety invariants remain strictly unmodified during live interaction
  };
\end{tikzpicture}%
}
\caption{Three-tier Triggered Deep Consolidation architecture (future extension of Section~\ref{sec:h5}). Routine bindings and same-coordinate rule shifts stay in zero-gradient Tier~1, invoking isolated Tier~3 adapter updates only when all four persistence, consistency, collision, and verification gates pass.}
\label{fig:h5}
\end{figure}

The proposed evaluation compares (a)~fixed-period gradient updates, (b)~matched-budget local Gated-Delta updates with uncentered offset (Proposition~\ref{prop:delta_contraction}), and (c)~full three-tier Triggered Consolidation (Figure~\ref{fig:h5}):
\begin{enumerate}
  \item \textbf{Threshold calibration:} Under independent isotropic Gaussian noise, set $\rho_{\mathrm{thr}}(\alpha)$ from the exact Beta quantile; under autocorrelated noise, calibrate the quantile empirically on independent streams preserving temporal dependence (Proposition~\ref{prop:consistency}'s AR(1) formula characterizes the ratio of expected energies $\rho^*$). Calibrate residual-plateau thresholds on reversible shifts and controlled representation collisions, omitting degenerate windows with $M_2=0$.
  \item \textbf{Transactional gate \& metrics:} Commit an isolated candidate adapter iff held-out cluster loss gain $G_{\mathrm{new}}=\mathcal{L}_{\mathrm{new,before}}-\mathcal{L}_{\mathrm{new,after}}\ge\delta_{\mathrm{gain}}$ and old-task drift $D_{\mathrm{old}}=\mathcal{L}_{\mathrm{old,after}}-\mathcal{L}_{\mathrm{old,before}}\le\delta_{\mathrm{safe}}$; report false-trigger rate, miss-trigger rate, $G_{\mathrm{new}}$, and multi-commit drift $D_{\mathrm{old}}$.
  \item \textbf{Embodied planning testbed:} Evaluate embodied manipulation/navigation logs with episode-reset object bindings, session-shifting rules, and sensor/human verification while keeping low-level controllers frozen.
\end{enumerate}

\end{document}